\documentclass[sigconf, nonacm]{acmart}

\usepackage{algorithm}
\usepackage{algpseudocode}
\usepackage{amsmath}
\usepackage{tikz}
\usepackage{multirow}
\usepackage{tabularray}
\usepackage{tabularx}
\usepackage{multirow}
\usepackage{booktabs}
\usepackage{graphicx}
\usepackage{subcaption}
\usepackage{hhline}
\usepackage{colortbl} 
\usepackage{arydshln}
\usepackage{lineno}
\usepackage{xcolor}

\newcommand{\darkcircle}[1]{%
  \tikz[baseline=(char.base)]{
    \node[
      shape=circle,
      draw,
      fill=black,
      text=white,
      inner sep=1pt,
      outer sep=0pt
    ] (char) {#1};
  }%
}

\AtBeginDocument{%
  }

\setcopyright{none}
\AtBeginDocument{\hypersetup{hidelinks}}

\begin{document}

\title[Aldebaran: Algorithm-system Co-design via Micro-cluster Balancing and Adaptive Query Searching for RAG]{Aldebaran: Algorithm-system Co-design via Micro-cluster Balancing and Adaptive Query Searching for Retrieval-Augmented Generation}
\author{Sanjali Yadav}
\affiliation{%
  \institution{University of Maryland}
  \city{College Park}
  \state{Maryland}
  \country{USA}
}

\author{Udit Gupta}
\affiliation{%
  \institution{Cornell University}
  \city{Ithaca}
  \state{New York}
  \country{USA}
}

\author{Tom Goldstein}
\affiliation{%
  \institution{University of Maryland}
  \city{College Park}
  \state{Maryland}
  \country{USA}
}

\author{Bahar Asgari}
\affiliation{%
  \institution{University of Maryland}
  \city{College Park}
  \state{Maryland}
  \country{USA}
}

\renewcommand{\shortauthors}{Yadav et al.}

\makeatletter
\renewcommand{\@mkauthors@iii}{%
  \hsize=\textwidth
  \global\setbox\mktitle@bx=\vbox{%
    \noindent\unvbox\mktitle@bx\par\medskip
    \centering\normalfont
    {\large
      Sanjali Yadav\textsuperscript{1}\quad
      Udit Gupta\textsuperscript{2}\quad
      Tom Goldstein\textsuperscript{1}\quad
      Bahar Asgari\textsuperscript{1}\par}%
    \smallskip
    {\normalsize
      \textsuperscript{1}University of Maryland, College Park\quad
      \textsuperscript{2}Cornell University\par}%
    \bigskip
  }%
}
\makeatother

\begin{abstract}

The proliferation of Retrieval-Augmented Generation (RAG) systems has driven distributed vector datastores to unprecedented scales, where retrieval latency and throughput become critical bottlenecks. Prior work has shown that partitioning datastores and routing queries to relevant shards can reduce retrieval overheads, but leaves significant performance on the table due to load imbalance across partitions and fixed search parameters that waste compute on easy queries. 

To further improve retrieval efficiency and system throughput, we present Aldebaran, an algorithm-system co-design framework that addresses these bottlenecks through two key contributions. First, we introduce a micro-cluster balancing approach, which decouples semantic grouping from physical sharding to create equal-capacity partitions, eliminating the straggler effect that forces GPU idle time at synchronization barriers. Second, we propose an adaptive per-query nprobe selection technique via a lightweight ML model that tailors search depth to query difficulty, reducing unnecessary computation without sacrificing retrieval quality. Across diverse datastore configurations and LLM architectures, Aldebaran reduces end-to-end retrieval latency by up to 1.61$\times$ over the strongest distributed baseline and over 8$\times$ over monolithic systems, while improving recall on difficult queries from 77.5\% to 91\%.

\end{abstract}


\keywords{Efficient Distributed Retrieval-Augmented Generation, Adaptive Query Searching}

\maketitle

\label{sec:intro}

\section{Introduction}

Large Language Models (LLMs) have become integral to modern society, powering everything from consumer chat interfaces to complex industrial and academic workflows. As demand scales, a primary challenge remains of ensuring these models provide accurate, up-to-date information while minimizing hallucinations. While architectural optimizations such as Mixture of Experts (MoE) \cite{dai2024deepseekmoeultimateexpertspecialization} and FlashAttention \cite{dao2022flashattentionfastmemoryefficientexact} improve inference efficiency, they do not inherently solve the problem of static training data.


Among the techniques that address this limitation, Retrieval-Augmented Generation (RAG) stands out by directly coupling LLMs with a dynamic external knowledge source. RAG stores information as vectorized documents in an external datastore, enabling the model to retrieve relevant, real-time context before generating a response. This architecture shifts the burden of knowledge acquisition away from the model parameters, allowing the LLM to function as a reasoning engine that treats retrieved data as a source of truth. Consequently, RAG improves factual accuracy and eliminates the need for frequent, computationally expensive fine-tuning. 

However, as RAG systems scale, they encounter a significant bottleneck caused by the linear growth of the vector datastore. While a larger knowledge base improves accuracy and depth, it introduces substantial storage and retrieval overhead. Because GPU memory (VRAM) is fully utilized by model weights and KV caches, large document indices are hosted in CPU memory. RAG systems exploit this by introducing a search phase that runs on the CPU in parallel with the GPU's token decoding stage, amortizing retrieval latency within inference time \cite{piperag}. However, as datastores expand to millions or billions of vectors, search time eventually exceeds decoding time, breaking this pipeline efficiency. When the index further exceeds the memory capacity of a single node, disk offloading creates unacceptable latency, requiring a transition to a distributed RAG model in which the datastore is sharded across a cluster of CPUs for parallel search.


The first challenge with scaling distributed RAG systems is managing the load imbalance inherent in massive distributed datastores \cite{hermes, vbase}. As these datastores reach a cardinality of millions or billions of tokens, the memory footprint exceeds the capacity of high-bandwidth GPU VRAM, which is already saturated by model weights. Consequently, the standard is to offload these documents to host-managed CPU memory. This setup enables a pipelined execution model where retrieval is decoupled from generation; while the GPU is occupied with the decode stage of the current token sequence, the CPU concurrently searches the datastore for relevant context to be injected into subsequent decoding steps. This asynchrony allows the system to overlap I/O-heavy retrieval with compute-heavy generation, hiding the search latency within the GPU's execution time.

However, for this pipeline to remain efficient, partitioning strategies must be strictly architecture-aware. To exploit spatial locality, datastores are typically partitioned by grouping semantically similar documents into clusters. Because the natural distribution of high-dimensional vectors is non-uniform, this leads to significant data skew and imbalanced cluster densities \cite{vbase}. In a parallel search model, the overall retrieval latency is governed by the straggler, which is the most heavily loaded cluster. Since the system must wait at a synchronization barrier for all shards to return results, a single over-loaded cluster forces the GPU to remain idle, negating the throughput gains of the distributed setup. Therefore, a robust architecture must implement load-balance-aware sharding to ensure near-uniform search latency across all parallel clusters.

The second challenge of a distributed RAG system lies in addressing the static execution overhead of current retrieval models. While prior studies \cite{hermes, ragcache,2021milvus,douze2024faiss,Dragon} provide varying search topologies for large-scale indices, they typically treat all queries as computationally equivalent. This lack of workload awareness results in poor resource utilization. If a query lacks complexity, for instance, by not requiring cross-domain data aggregation, it should not necessitate the same hardware budget or interconnect bandwidth as a multifaceted request. Over-provisioning resources for such straightforward queries leads to significant computational waste and increased tail latency.

To combat these two challenges, we introduce Aldebaran which leverages algorithm system co-design to first create a balanced partioning of datastores via a micro-clustering technique to alleviate the load imbalance among the datastore partitions and then introduces a way of defining query difficulty and trains a machine learning model to take the query difficulty and predict the optimal hardware budget to search that query. Aldebaran also introduces a way to setup the cluster topology of cpu nodes such that it naturally helps with the adaptive query implementation efficiently. 

To address the dual challenges of load imbalance and static execution, we introduce Aldebaran, a framework leveraging algorithm-system co-design to optimize distributed RAG performance. The core components of Aldebaran include:
\begin{itemize}
    \item \textbf{Micro-Clustering for Load Balancing:} We propose a micro-clustering technique that creates fine-grained, balanced partitions of the datastore. By decoupling semantic grouping from physical shard size, Aldebaran alleviates data skew and ensures near-uniform search latency across distributed nodes, reducing the latency differential between the slowest and fastest clusters from 4.37$\times$ to 1.17$\times$ on real-world web-scale data. 
    \item \textbf{Predictive Resource Allocation:} We define a metric for query difficulty and utilize a trained machine learning model to predict the optimal hardware budget for each request. This allows the system to dynamically scale compute cycles, preventing over-provisioning for easy queries while scaling search depth for hard ones, improving recall on difficult queries from 77.5\% to 91\% with up to 8$\times$ lower predictor overhead than sampling-based alternatives.
    \item \textbf{Co-designed Cluster Topology:} Aldebaran utilizes a cluster organization of CPU nodes designed to facilitate the efficient implementation of our adaptive search, delivering end-to-end speedups of up to 1.61$\times$ over Hermes \cite{hermes} and 8.86$\times$ over monolithic RAG pipelines across diverse LLM architectures and retrieval configurations.
    
\end{itemize}

\label{sec:background}

\begin{figure}[b]
    \centering
    \vspace{-15pt}
    \includegraphics[width=0.48\textwidth, scale=0.7]{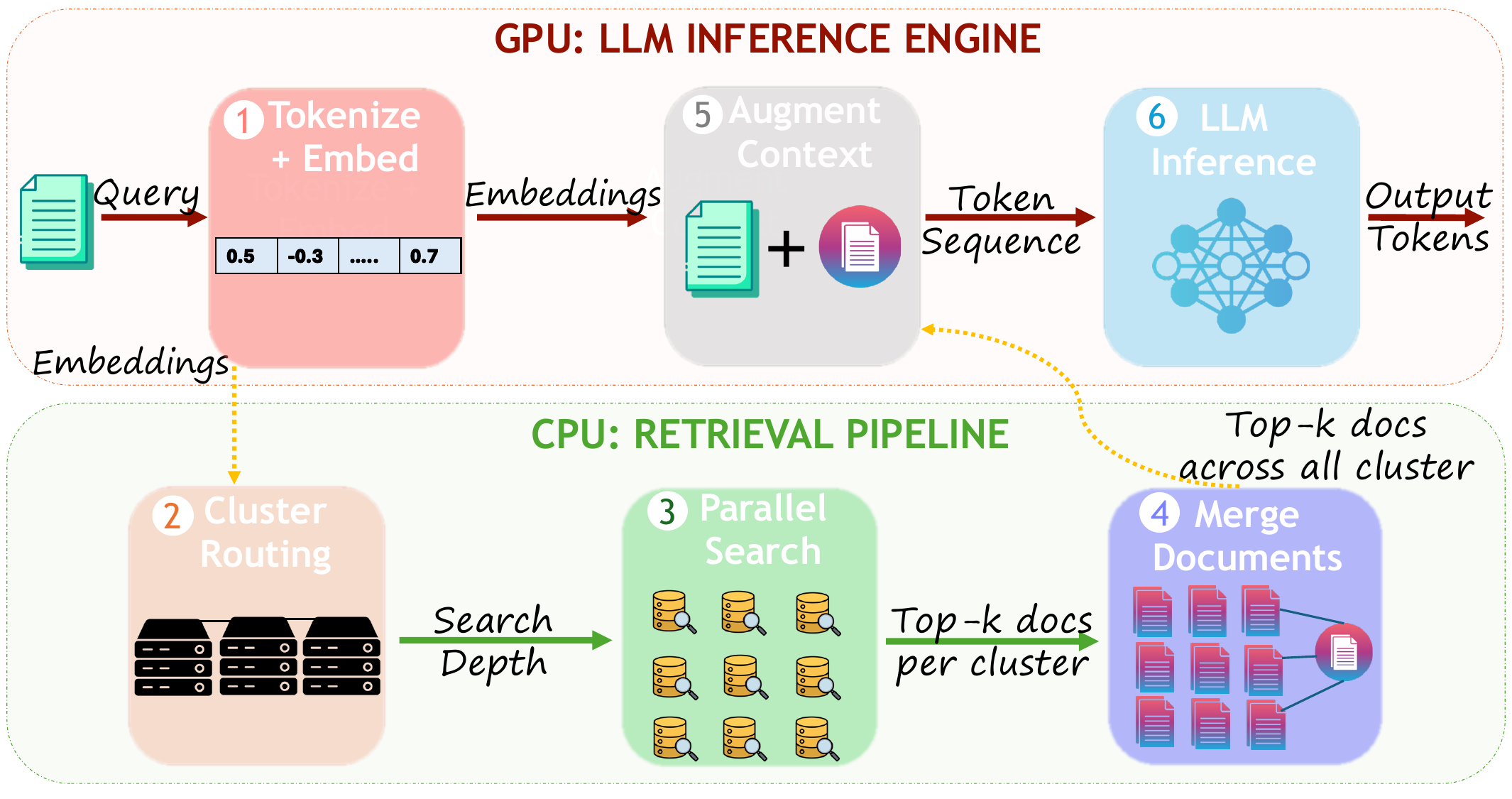}
    \vspace{-15pt}
    \caption{Heterogeneous CPU-GPU Pipeline for Distributed Retrieval.}
    \label{fig:cpu-gpu-pipeline}
\end{figure}

\begin{figure*}[h]
\vspace{-0pt}
  \includegraphics[width=2.1\columnwidth, scale=0.3]{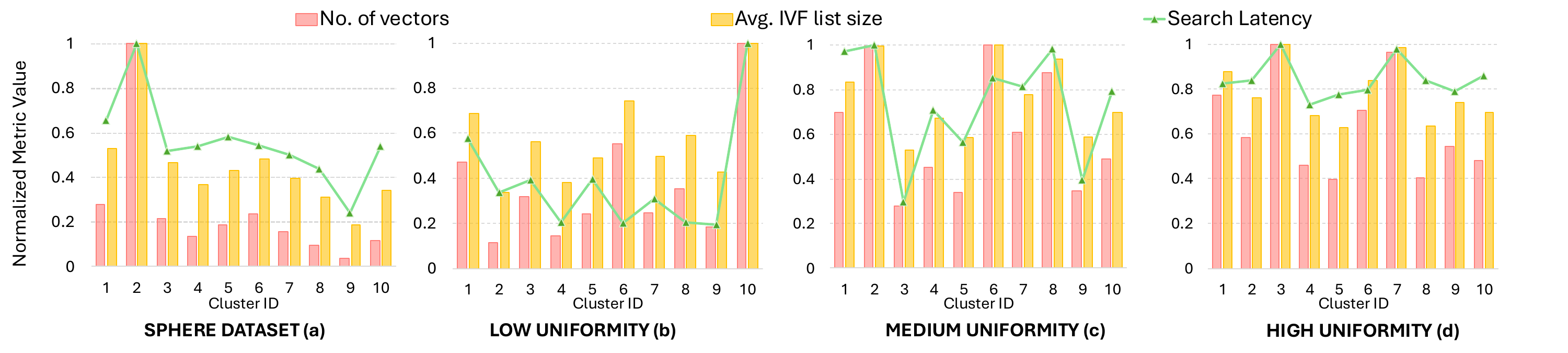}
  \vspace{-20pt}
  \caption{Load imbalance across CPU clusters for SPHERE (a) and synthetic datasets (b-d). Metrics are normalized to the maximum observed value within each dataset. High skew in vector distribution leads to significant latency variance.}
  \label{fig:load-imbalance-hermes}
  \vspace{-10pt}
\end{figure*}

\section{Background}
The end-to-end efficiency of a RAG system depends on the seamless integration of high-dimensional vector similarity search with the LLM inference pipeline. This process begins with an embedding model that transforms raw document chunks into vectorized representations stored within a specialized datastore. During the inference phase, the system performs a k-Nearest Neighbor (k-NN) search to identify documents semantically similar to the query embedding \cite{lewis2021retrievalaugmentedgenerationknowledgeintensivenlp}. To maintain high throughput in production environments, modern architectures must avoid sequential bottlenecks by overlapping this CPU-bound retrieval with GPU-bound token decoding.

\subsection{Vector Indexing and FAISS}

The FAISS framework \cite{douze2024faiss} serves as the industry standard for managing large-scale vector indices by utilizing Inverted File Indexes (IVF) \cite{ivf} to bypass the exhaustive $O(N)$ cost of flat searching. The framework partitions the high-dimensional vector space into numerous Voronoi cells, each defined by a central centroid. This index construction is performed as an offline preprocessing step, as the computational intensity of clustering large-scale datastores makes online indexing impractical. During the inference phase, a coarse quantizer identifies a subset of these centroids that are closest to the query based on the Inner Product (IP) distance metric. The search depth, determined by the $nprobe$ parameter, restricts distance calculations to a specific fraction of the total datastore. While a higher $nprobe$ increases retrieval accuracy, it linearly scales the computational overhead and memory traffic.

To mitigate the massive DRAM footprint and memory bandwidth bottlenecks inherent in large-scale indices, vectors are typically compressed using quantization techniques. While more aggressive formats such as SQ4 (4-bit scalar quantization) or PQ256 (Product Quantization with 256 centroids per subspace) \cite{sq} offer superior memory reduction, they often introduce significant quantization error that degrades retrieval recall. Prior work \cite{hermes} has established that SQ8 Scalar Quantization provides the optimal tradeoff between retrieval accuracy and hardware latency. By converting 32-bit floating-point values into 8-bit integers, SQ8 provides a $4\times$ reduction in memory pressure and allows the CPU to leverage SIMD instructions, such as AVX-512, to accelerate parallel Inner Product computations while maintaining the precision necessary for effective RAG performance \cite{shen2024understandingsystemstradeoffsretrievalaugmented}. 

Despite these optimizations, a fundamental limitation remains in the structural load imbalance inherent to IVF-based indexing. Because real-world semantic distributions are non-uniform and often contain hotspots, the resulting IVF lists vary significantly in length. In a distributed environment, this non-uniformity manifests as computational skew, where certain nodes process significantly more vectors than others and become the bottleneck for the entire system. Addressing this skew requires understanding how retrieval fits into the broader CPU-GPU pipeline.

\subsection{CPU-GPU Pipelined Inference}

Efficient execution requires an asynchronous pipelining model where GPU-managed tokenization and embedding generation are decoupled from CPU-managed retrieval. This process is initiated at a fixed interval, or retrieval stride, which dictates how frequently the system seeks external context during long sequence generation \cite{piperag}. As illustrated in the execution flow in Figure \ref{fig:cpu-gpu-pipeline}, the GPU first tokenizes and embeds the query. These embeddings are then offloaded to the CPU retrieval pipeline, which performs cluster routing to identify relevant segments of the datastore.

The CPU cluster then executes a parallel search across document shards. The search depth, the number of IVF lists or centroids explored, directly influences the latency of this stage. Once each cluster identifies its local top-k documents, the results are consolidated during the merge phase to identify the most relevant context across the entire distributed system. These documents are then returned to the GPU to augment the context, allowing the LLM to finish the inference cycle and generate the final output tokens.

\begin{figure}[h]
    \centering
    \vspace{-10pt}
    \includegraphics[width=0.40\textwidth, scale=0.4]{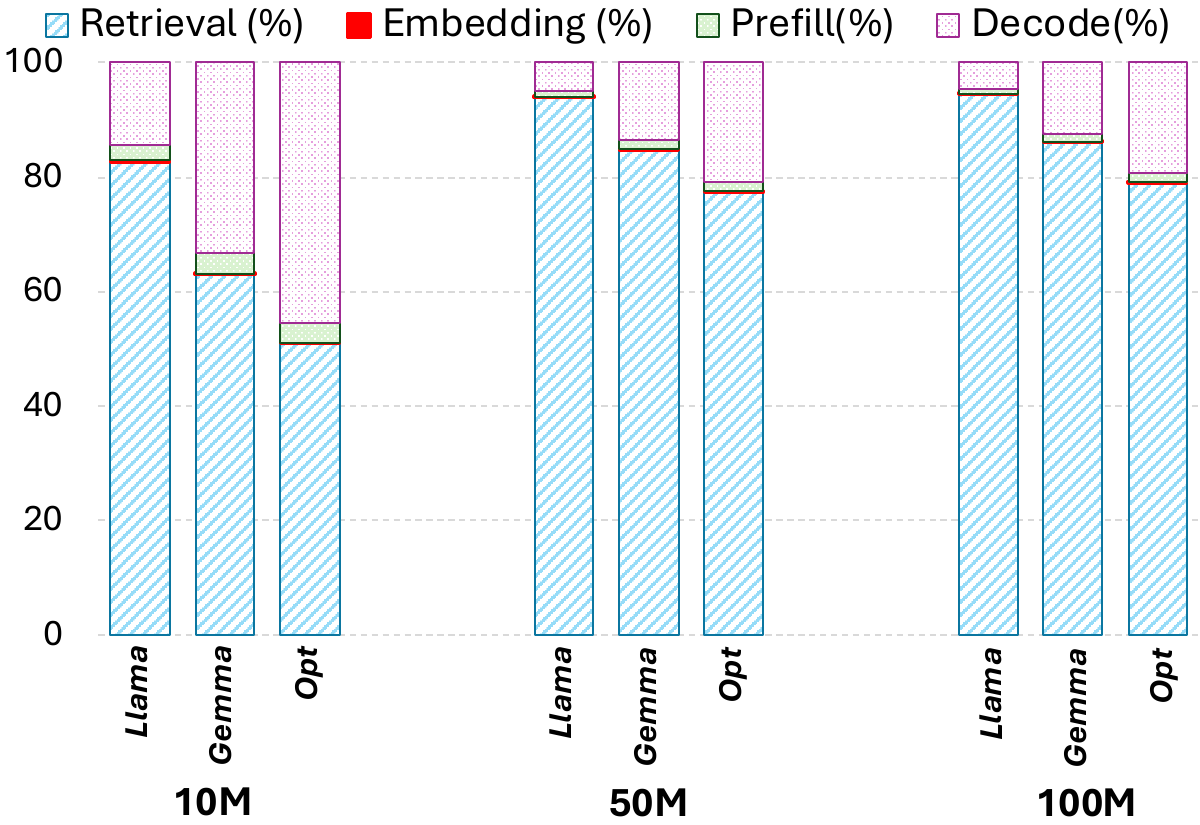}
    \vspace{-12pt}
    \caption{End-to-end RAG latency breakdown between CPU-bound retrieval and GPU-bound LLM inference across varying datastore scales and model architectures. }
    \label{fig:e2e-breakdown}
    \vspace{-10pt}
\end{figure}

The efficiency of this pipeline is highly sensitive to the interaction between the retrieval stride, embedding dimensionality, and total document cardinality. While prior work achieves efficient CPU-GPU overlap on smaller datastores, a \textit{retrieval wall} emerges as the corpus scales. To characterize it, Figure~\ref{fig:e2e-breakdown} profiles the baseline RAG pipeline, comparing the CPU retrieval phase against GPU-side LLM inference, which we further decompose into its embedding, prefill, and decode phases. We sweep the datastore size at a batch size of 32 with 512 input and 256 output tokens, across three architectures spanning a range of model sizes: Llama-3.2-3B~\cite{touvron2023llamaopenefficientfoundation}, Gemma-2-9B~\cite{gemmateam2024gemmaopenmodelsbased}, and OPT-13B~\cite{zhang2022opt}.

As the datastore grows, CPU retrieval consumes a steadily larger share of end-to-end latency. This balance also shifts with model scale as smaller, faster models spend a higher proportion of time in retrieval, whereas larger models partially mask retrieval overhead behind slower decoding phases. Pairing a small-to-midsize model with a large corpus to rival the performance of a much larger model is a common, cost-efficient deployment strategy \cite{wang2024characterizingnetworkrequirementsgpu, izacard2022atlasfewshotlearningretrieval}. As corpora scale toward billions of vectors and serving shifts to throughput-oriented batched regimes, where GPU decoding cost is amortized across a batch but retrieval is paid per request, the search phase increasingly dominates end-to-end latency, making it imperative to optimize it. 


\label{sec:motivation}

\section{Motivation}

The motivation for Aldebaran stems from two fundamental limitations we observe in systems employing distributed CPU datastores and/or the FAISS framework for large-scale retrieval~\cite{hermes, piperag, ragcache}: \textbf{(1)} load imbalance among clusters arising from semantic partitioning and \textbf{(2)} a rigid, query-agnostic search budget. This section examines each in detail.


\subsection{Not All Clusters Are Created Equal}

To quantify the severity of load imbalance, we present Figure~\ref{fig:load-imbalance-hermes}, which considers a deployment with 10 CPU clusters across which document vectors are distributed. The vectors are drawn from SPHERE, a pre-encoded, web-scale subset of Common Crawl~\cite{sphere}, and partitioned using k-means to assign vectors to clusters. Within each cluster, an IVF coarse quantizer further organizes vectors into inverted lists, following the methodology of recent work in this space~\cite{hermes}. To isolate the effect of data distribution, we evaluate synthetic datasets ranging from high to low uniformity. We observe that as skew increases, load imbalance intensifies and the search latency gap between the slowest and fastest clusters widens.  

Figure~\ref{fig:load-imbalance-hermes} reports normalized values for vector count, average IVF list size, and search latency at a fixed search depth across all clusters. Search latency is strongly correlated with both vector count and average IVF list size, as the cluster with the largest vector count and longest average IVF list consistently exhibits the highest latency. Because retrieval across clusters proceeds in parallel, the slowest cluster becomes the bottleneck for the entire search, making load imbalance a first-order determinant of end-to-end retrieval latency.

\subsection{One Size Does Not Fit All Queries}
A second limitation of existing systems is their treatment of all queries uniformly, regardless of intrinsic difficulty. Consider the query \textit{"What band recorded the album Abbey Road?"} The answer is highly concentrated in embedding space: \textit{"Abbey Road"} and \textit{"The Beatles"} co-occur so frequently and distinctively that the relevant document almost certainly resides within one or two nearby IVF clusters, requiring only a small \texttt{nprobe} to retrieve correctly. In contrast, the query \textit{"Which US President signed the legislation that created the Interstate Highway System?"} requires matching across semantically adjacent but distinct concepts like \textit{"Interstate Highway System"}, \textit{"Federal Aid Highway Act"}, \textit{"Eisenhower"}, and \textit{"1956"}, which may be distributed across several clusters depending on corpus chunking and embedding geometry. Retrieving the correct document with high confidence demands a significantly larger \texttt{nprobe}.

\begin{figure}[t]
    \centering
    \includegraphics[width=0.5\textwidth, scale=0.7]{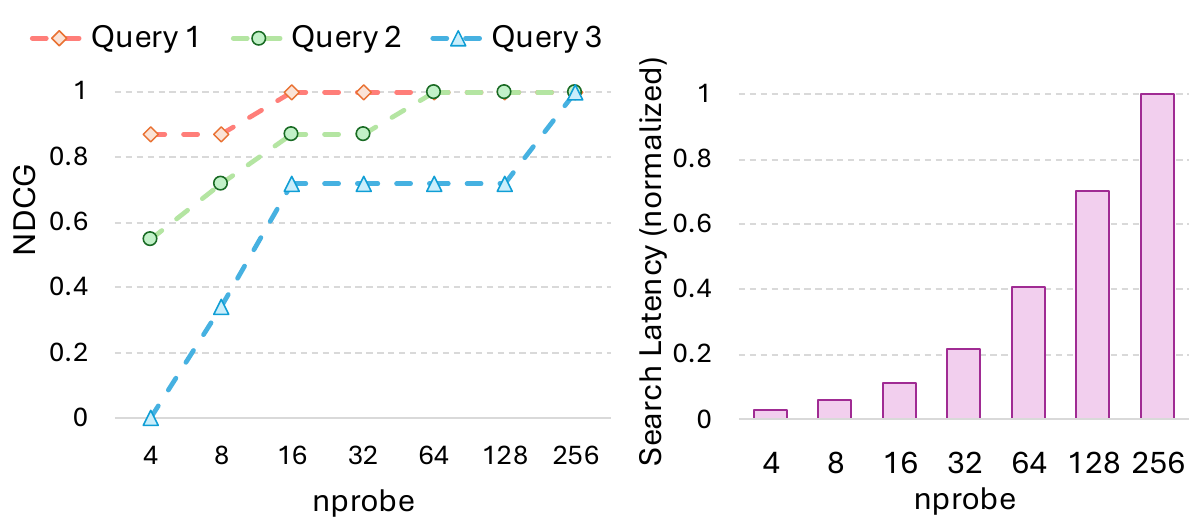}
    \vspace{-12pt}
    \caption{Impact of query difficulty on the accuracy-latency trade-off. The left plot shows retrieval accuracy (NDCG) vs. nprobe for queries of varying difficulty levels. The right plot shows the corresponding search latency, normalized to the maximum latency, as nprobe increases.}
    \label{fig:query_diff}
    \vspace{-16pt}
\end{figure}

Figure~\ref{fig:query_diff} plots retrieval accuracy as a function of \texttt{nprobe} for queries of varying difficulty (left) and illustrates the search latency associated with those \texttt{nprobe} settings (right). Using queries from TriviaQA \cite{joshi2017triviaqalargescaledistantly}, retrieval accuracy is measured via Normalized Discounted Cumulative Gain (NDCG) against ground-truth rankings from an exhaustive brute-force search. The right plot specifically shows that search latency scales with \texttt{nprobe}, with values normalized to the maximum observed latency. Queries that achieve high accuracy at low \texttt{nprobe} values can be served with substantially less computation; as shown in the figure, reducing the \texttt{nprobe} size directly reduces search latency. Consequently, allocating these easy queries the same search budget as harder ones wastes resources and unnecessarily inflates latency. This observation motivates a query-adaptive search budget that dynamically allocates \texttt{nprobe} based on per-query difficulty to improve both efficiency and retrieval quality.

While prior works have explored adaptivity in related contexts, none address the same problem as Aldebaran. PipeRAG~\cite{piperag} does dynamically adjust \texttt{nprobe} across retrieval calls, but this adaptivity operates at the system scheduling level as the search budget is determined by how much pipeline slack exists between the CPU retrieval and GPU inference stages at a given moment, with no consideration of whether the query itself is inherently easy or hard to answer. Quake~\cite{quake}, on the other hand, does adapt \texttt{nprobe} on a per-query basis using a recall estimation model, making it the closest prior work in spirit to our approach. However, Quake operates on a single partitioned index on one node, and its adaptivity is driven by changes in index structure over time rather than intrinsic query difficulty. Aldebaran takes a different stance, as we argue that the search budget should be a function of the query itself, and that a well-designed distributed retrieval system can determine this budget efficiently. 

\label{sec:aldebaran}

\section{Aldebaran}


Aldebaran is an algorithm-system co-design framework engineered to mitigate the scalability and efficiency bottlenecks inherent in large-scale distributed RAG. To surpass the limitations of static retrieval models, Aldebaran introduces inference-time adaptivity to the retrieval pipeline, optimizing for both latency and energy efficiency. Our framework achieves these goals through three integrated contributions. First, we propose a micro-clustering algorithm that enables fine-grained partitioning of the vector datastore. By decoupling semantic grouping from physical shard size, this technique provides granular control over data distribution, alleviating the impact of load imbalance and computational skew across distributed nodes. Second, we formalize a metric for query difficulty, which serves as the foundation for training a lightweight machine learning model. This model predicts the optimal hardware budget on a per-query basis, allowing the system to dynamically scale compute cycles and prevent resource over-provisioning for low-complexity requests. Finally, we implement a specialized cluster topology designed to facilitate the seamless execution of our adaptive search logic. This organization allows the system to allocate hardware budgets at a finer scale while maintaining transparency to concurrent system processes. By tightly coupling these data-sharding and resource-allocation strategies, Aldebaran transforms distributed retrieval into a workload-aware, scalable architecture.

\subsection{Micro-Clustering Algorithm}

\begin{figure}[t]
    \centering
    \includegraphics[width=0.48\textwidth, scale=0.7]{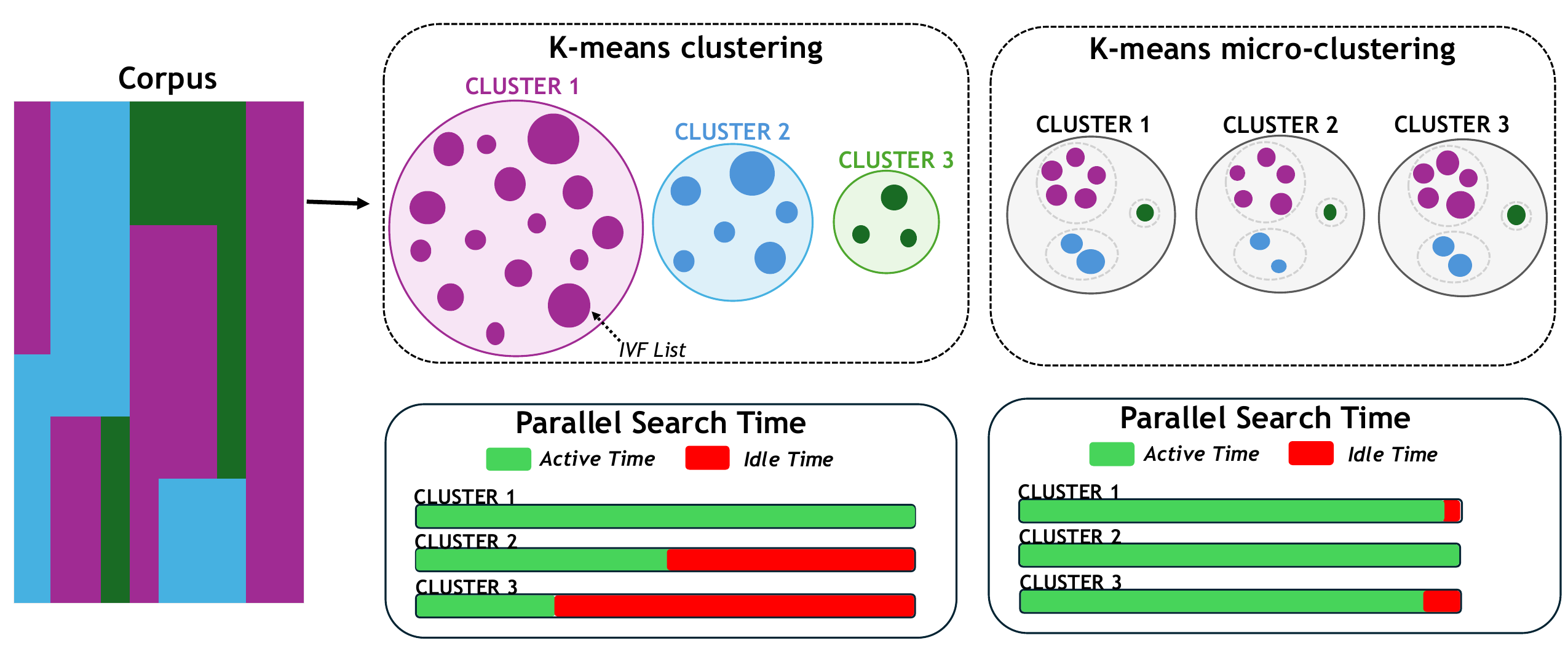}
    \vspace{-12pt}
    \caption{Comparison of standard K-means (left) vs. Aldebaran’s micro-clustering (right) on a given corpus. Standard K-means conflates semantic grouping with physical sharding, leading to significant load imbalance and idle time at the synchronization barrier. Aldebaran decouples these objectives, packing fine-grained micro-clusters into balanced cluster shards to equalize parallel search time and eliminate the straggler effect.}
    \label{fig:clustering_vs_micro_clustering}
    \vspace{-18pt}
\end{figure}

Standard K-means for distributed index construction conflates two competing objectives: semantic coherence, which requires grouping similar vectors into the same shard to ensure high retrieval recall, and load balance, which requires uniform shard sizes to prevent stragglers from dominating search latency. As illustrated in Figure~\ref{fig:clustering_vs_micro_clustering} (left), vanilla K-means produces shards governed by the natural non-uniform density of the dataset. Thus, the largest shard becomes a persistent bottleneck while smaller shards sit idle at the synchronization barrier. Prior work, Hermes \cite{hermes}, addresses this heuristically by reseeding K-means and selecting the lowest-imbalance result, which lacks a rigorous mathematical guarantee and often may sacrifice semantic coherence in the process.

Aldebaran resolves this tension by decoupling the two objectives into independent optimization steps. Rather than forcing K-means to satisfy both constraints simultaneously, we treat sharding as a two-stage process: a geometric stage that clusters purely for semantic coherence, followed by a combinatorial stage that assigns clusters to shards purely for balance.

\textbf{Stage 1: Micro-cluster construction.} We train a K-means quantizer with $M$ centroids over the full datastore, where $M$ represents a large number of micro-clusters and $K$ represents the total number of physical shards ($M \gg K$), producing fine-grained micro-clusters that tile the vector space semantically (see Stage 1 of Algorithm \ref{alg:aldebaran_construction}). The condition $M \gg K$ is architecturally critical as it provides the load balancer with sufficient \textit{atomic units} to achieve tight balance while ensuring each micro-cluster covers a semantically tight region so that any grouping of micro-clusters into a shard remains meaningful.

\textbf{Stage 2: Load-balanced shard assignment.} Given the micro-cluster sizes, we assign micro-clusters to $K$ shards to minimize the size of the largest shard, which serves as the primary synchronization bottleneck. We apply the Longest Processing Time (LPT) heuristic \cite{lpt} in Algorithm \ref{alg:aldebaran_construction}, which sorts micro-clusters by descending size and greedily assigns each to the currently least-loaded shard. As shown in Figure~\ref{fig:clustering_vs_micro_clustering} (right), this produces shards that are composites of multiple micro-clusters with nearly identical total vector counts and IVF list sizes. Unlike prior reseeding approaches, LPT provides a formal guarantee that the resulting maximum shard size will never exceed the theoretical optimum by more than approximately one-third. This ensures that search latency remains predictable and near-optimal regardless of how skewed the 
underlying vector distribution may be.

\begin{figure}[b]
    \centering
    \vspace{-16pt}
    \includegraphics[width=0.45\textwidth, scale=0.7]{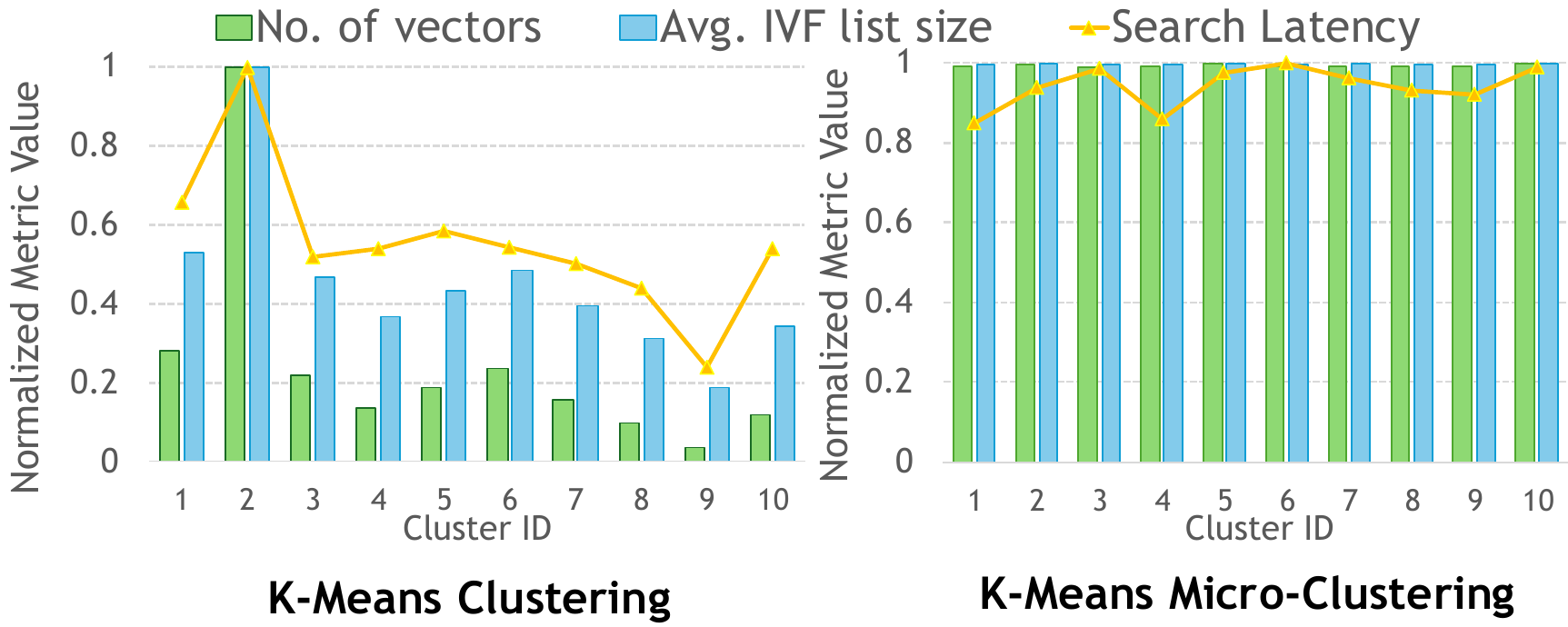}
    \vspace{-12pt}
    \caption{Compared to standard K-means (left), Aldebaran’s micro-clustering (right) produces near-uniform cluster shard capacities on SPHERE dataset ~\cite{sphere}. This structural balance minimizes search latency variance across distributed nodes, ensuring that parallel retrieval is not throttled by slower shards.}
    \label{fig:micro_clustering_sphere}
    \vspace{-10pt}
\end{figure}

We evaluate the structural impact of micro-clustering on the SPHERE dataset \cite{sphere} compared to standard K-means partitioning. As illustrated in Figure \ref{fig:micro_clustering_sphere}, Aldebaran's micro-clustering achieves significantly more uniform vector counts and average IVF list sizes across shards. While standard K-means exhibits high variance in cluster density, our approach ensures that parallel search operations are balanced. The critical takeaway is the reduction in computational skew; the latency gap between the straggler and the fastest cluster is substantially narrower with micro-clustering than in vanilla K-means. As detailed in Section ~\ref{subsec:load}, this load-balanced architecture eliminates the search-time bottleneck without sacrificing retrieval accuracy, facilitating higher throughput by reducing idle time at the synchronization barrier. 

Unlike traditional hot-partition replication, which duplicates frequently accessed IVF lists across clusters to mitigate runtime skew, micro-clustering achieves balance while remaining workload-agnostic and memory-neutral. Replication suffers from three primary limitations that our approach avoids. First, it leaves individual IVF list sizes large, preserving data imbalance at the list granularity; micro-clustering directly alleviates this while preventing hot-partition co-location. Second, shifting query distributions requires significant orchestration overhead to dynamically track and replicate shifting "hot" lists on the fly. Third, replication is inherently memory additive, a critical constraint for massive vector datasets, whereas micro-clustering introduces no memory overhead.

Furthermore, this data-side load balancing via micro-clustering is orthogonal to compute-side load balancing, which dynamically schedules thread workers to distribute computational tasks within a cluster. While micro-clustering ensures that each cluster is allocated a balanced data footprint, compute-side scheduling guarantees that threads process that data efficiently within the node. In fact, libraries like FAISS inherently handle this intra-node dynamic worker scheduling, allowing both techniques to be applied concurrently and orthogonally to maximize efficiency.

\textbf{Stage 3: Construction Phase and Metadata.} This index construction is performed offline in both Aldebaran and prior works. While the initial K-means training represents the primary computational cost, the micro-clustering approach adds only a negligible overhead; specifically, the Stage 2 assignment requires just $O(M \log M)$ operations, which is insignificant relative to the overall build time. The offline finalization of the index and the preservation of metadata (centroids $C$ and mapping $\phi$) are formalized in Stage 3 of Algorithm \ref{alg:aldebaran_construction}. 

Importantly, the micro-cluster centroids computed in Stage 1 are retained and reused at query time. They provide a complete relevance profile over the shard structure without requiring an expensive index traversal or an additional sampling phase. These centroids form the foundation of Aldebaran’s adaptive search framework.

\begin{algorithm}[t]
\caption{Aldebaran: Micro-clustering Algorithm}
\label{alg:aldebaran_construction}
\begin{algorithmic}[1]

\Require Dataset $\mathcal{D} = \{v_i\}_{i=1}^{N}$, \# of micro-clusters $M$, \# of shards $K$ ($M \gg K$), iterations $T$
\Ensure Shard indices $\{\mathcal{I}_k\}_{k=1}^{K}$, centroids $C \in \mathbb{R}^{M \times d}$, assignment map $\phi: [M] \to [K]$

\Statex \textbf{// Stage 1: Micro-cluster Construction (Semantic)}
\State $C \leftarrow \textsc{KMeans}(\mathcal{D}, M, T)$ \Comment{Primary computational cost (Offline)}
\For{each $v_i \in \mathcal{D}$}
    \State $\mu(i) \leftarrow \text{arg}\max_{m \in [M]} \langle v_i, c_m \rangle$ \Comment{Semantic tiling}
\EndFor
\State $\{s_m\}_{m=1}^M \leftarrow \text{count\_vectors}(\mu)$ \Comment{Micro-cluster sizes}

\Statex \textbf{// Stage 2: Load-Balanced Shard Assignment}
\State $\pi \leftarrow \textsc{ArgSort}(\{s_m\}, \text{descending})$ \Comment{$O(M \log M)$ overhead}
\State $H \leftarrow \textsc{MinPriorityQueue}(\{(0, k) : k \in [K]\})$ 
\For{$j = 1$ \textbf{to} $M$}
    \State $(load, k^*) \leftarrow H.\textsc{Pop}()$ 
    \State $\phi(\pi(j)) \leftarrow k^*$ \Comment{Combinatorial assignment}
    \State $H.\textsc{Push}(load + s_{\pi(j)}, k^*)$
\EndFor

\Statex \textbf{// Stage 3: Construction Phase and Metadata}
\For{each shard $k \in [K]$}
    \State $\mathcal{V}_k \leftarrow \{v_i \in \mathcal{D} : \phi(\mu(i)) = k\}$ 
    \State $\mathcal{I}_k \leftarrow \textsc{BuildIVF}(\mathcal{V}_k)$ \Comment{Offline shard finalization}
\EndFor
\State \textbf{retain} $C, \phi$ \Comment{Reused at query time for relevance profiling}

\State \Return $\{\mathcal{I}_k\}_{k=1}^{K}, C, \phi$
\end{algorithmic}
\end{algorithm}

\subsection{Adaptive Query Search}

To effectively navigate the trade-offs between retrieval accuracy and system throughput, Aldebaran moves beyond query-agnostic search configurations. We observe that \textit{difficulty} in a distributed RAG context is not a monolithic query property but a localized phenomenon. We define query difficulty as a local density estimation problem. For a global query $q \in \mathbb{R}^d$ and a partitioned datastore $\mathcal{D} = \{C_1, C_2, \dots, C_K\}$, we define the local ground truth $\mathcal{G}(q, C_i)$ as the set of vectors in cluster $C_i$ that belong to the global top-$k$ nearest neighbors.The target label for our model, $y_{q,i}$, is the minimum $nprobe$ such that:$$Recall(q, C_i, nprobe) = \frac{|\mathcal{R}(q, C_i, nprobe) \cap \mathcal{G}(q, C_i)|}{|\mathcal{G}(q, C_i)|} \geq \tau$$where $\mathcal{R}$ is the set of retrieved vectors and $\tau$ is the recall threshold. This formulation treats each cluster as an independent retrieval unit, allowing the model to learn that irrelevant clusters (where $\mathcal{G}(q, C_i) = \emptyset$) can be processed with a minimal $nprobe$, effectively pruning them from the critical path of the parallel search.

\begin{figure}[t]
    \centering
    \vspace{-12pt}
    \includegraphics[width=0.47\textwidth, scale=0.7]{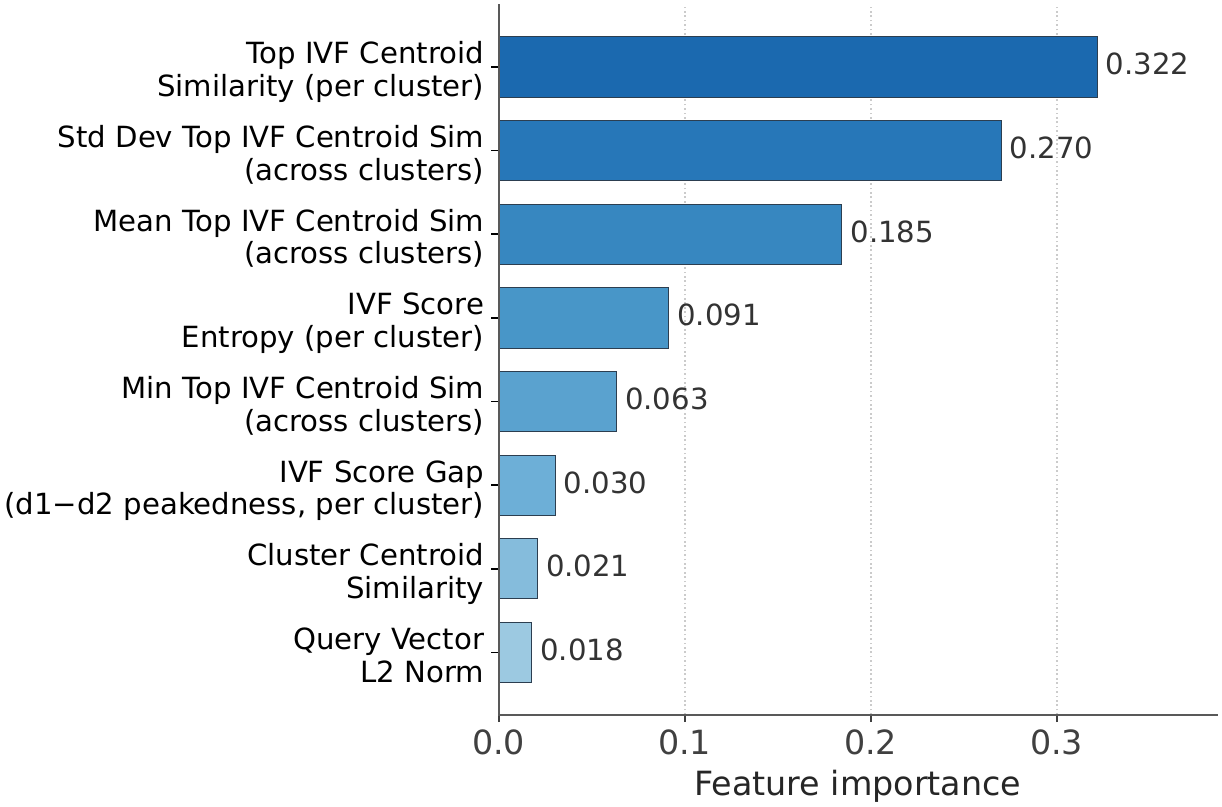}
    \vspace{-13pt}
    \caption{Feature Importance for GBR Search Depth Prediction.}
    \label{fig:feature-imp}
    \vspace{-18pt}
\end{figure}

To quantify query difficulty, Aldebaran leverages a three-tiered feature extraction process that operates on the query embedding, cluster-level centroids, and local index quantizers. As shown in Figure~\ref{fig:feature-imp}, the model prioritizes features that characterize both global alignment and local cluster geometry to differentiate between globally ambiguous and locally concentrated requests. We discuss each tier below:

\textbf{Centroid Relevance Features: } At the first tier, centroid relevance features identify which physical shards are likely to contain relevant document subsets by computing the relevance of query $q$ against the set of $K$ cluster centroids $\{\mu_1, \dots, \mu_K\}$. Specifically, the \textbf{centroid similarity} is calculated as the inner product $\langle q, \mu_c \rangle$, yielding a scalar where values closer to 1.0 indicate high semantic alignment with the documents in shard $c$. 

\textbf{Intra-Cluster IVF: } The second tier involves intra-cluster IVF features that probe the internal geometry of each shard’s IVF list by querying its internal coarse quantizer. The \textbf{nearest centroid distance} measures the maximum inner product between the query and the nearest internal IVF centroid, where a low value indicates the query is \textit{off-distribution} for that specific cluster.
    
The \textbf{normalized gap} is formulated as $(d_1 - d_2) / (|d_1| + \epsilon)$, where $d_1$ and $d_2$ are the inner product similarity scores between the query vector $q$ and the cluster's internal Inverted File (IVF) centroids. Specifically, $d_1$ represents the similarity to the nearest internal IVF centroid, indicating how well the query aligns with the primary local Voronoi cell, while $d_2$ represents the similarity to the second-nearest internal centroid. This feature identifies queries uniquely aligned with a specific inverted list; a small gap indicates high ambiguity between multiple lists. Additionally, the \textbf{softmax entropy} feature provides a broader measure of ambiguity across all probed IVF lists within the shard, designating a cluster as hard if relevance is diffused across many local centroids.

\begin{figure*}[t]
\vspace{-0pt}
  \includegraphics[width=1.9\columnwidth, scale=0.05]{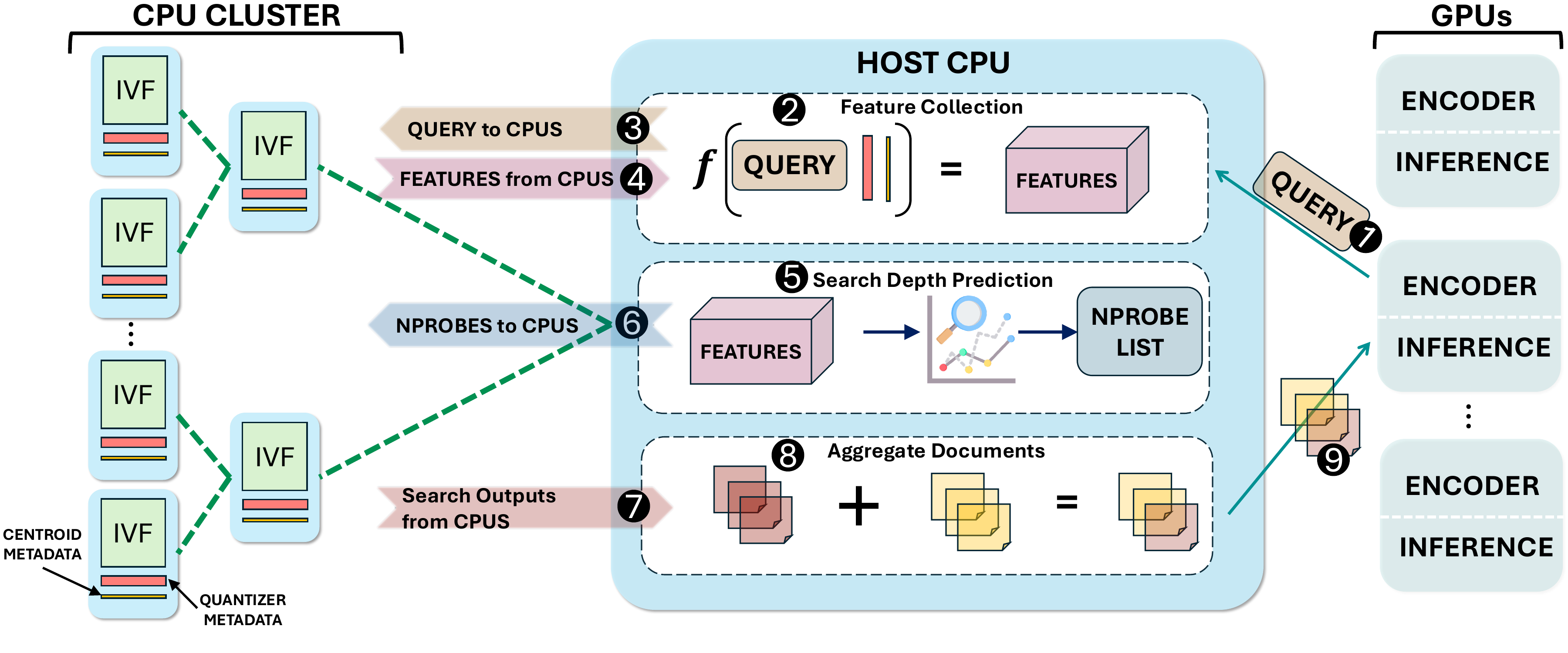}
  \vspace{-15pt}
  \caption{The Aldebaran Execution Pipeline: Upon query encoding, the root node orchestrates a two-phase dispatch. In Phase 1, the query is propagated to all clusters to extract local features, which are aggregated at the root to drive the GBR-based $nprobe$ prediction. In Phase 2, the root dispatches these personalized search budgets to each cluster's IVF index. Retrieved candidates are then merged through the tree topology, where internal nodes perform intermediate $k$-selection to distribute aggregation costs before the final top-$k$ results are streamed to the GPU.}
  \label{fig:high-level}
  \vspace{-10pt}
\end{figure*}

\textbf{Query-Level Aggregates: } Finally, query-level aggregates provide the model with global context by characterizing the overall complexity of the query across the entire index. These statistics include the \textbf{global structural fit}, which determines if the query fits the total index structure, and the \textbf{hard cluster count}, which discretely counts shards where the local gap falls below a critical threshold (e.g., $0.02$). By aggregating these local entropy and distance metrics into global signals, the model can distinguish between queries that are globally ambiguous and those that are locally concentrated, allowing for precise, topology-aware $nprobe$ allocation.

Crucially, this feature extraction process is extremely lightweight, occupying only a fraction of a millisecond at inference time. The system performs a handful of fast flat searches over small centroid quantizers containing approximately 2,000 centroids, rather than traversing the millions or billions of vectors in the primary datastore. This minimal overhead ensures that the logic for adaptivity remains off the critical path, never becoming a bottleneck for the broader retrieval pipeline.

To effectively map multidimensional feature vectors to actionable search budgets, Aldebaran utilizes a Gradient Boosting Regressor (GBR) operating within a specifically engineered logarithmic learning space. Rather than predicting $nprobe$ as a raw linear integer, the model is trained on a log-transformed target, $\hat{y}_{q,i} = \log_2(nprobe_{q,i})$. This transformation is mathematically critical because the operational cost of a search is defined by relative scale rather than additive increments. In a linear coordinate system, standard loss functions (like MSE) disproportionately penalize errors at the high end of the range, for example, like treating a 10-unit deviation at $nprobe=1000$ as significantly worse than a 1-unit deviation at $nprobe=1$. However, in the search system, the latter represents a $2\times$ increase in workload, while the former is a negligible $1\%$ variance.

By regressing in $\log_2$ space, the model treats every doubling of the search budget as an equivalent unit of error, ensuring proportional sensitivity across the entire $nprobe$ dynamic range. This approach provides a more stable gradient signal, preventing the model from sacrificing accuracy in low-latency regimes to satisfy large-magnitude outliers. Finally, the continuous log-space prediction is snapped to the nearest valid discrete bucket during inference; this ensures that predicted search depths are natively executable by the underlying FAISS-based indices without requiring a separate translation layer. 

By integrating asymmetric sample weighting with this logarithmic loss, the model moves beyond simple value prediction to effectively determine the required search depth for each query. This unified formulation ensures the learning process is governed by the relative impact of errors, while the asymmetric penalty enforces a safety margin against under-retrieval. The result is a workload-aware engine that pursues computational efficiency while maintaining the accuracy standards.

\subsection{Clustering Topology}

The structural foundation of Aldebaran is a tree-based topology that physically partitions the corpus into independent cluster indices, each equipped with its own locally-trained IVF coarse quantizer. Unlike a monolithic index where a single configuration governs the entire search space, this partitioned structure enables per-cluster search budget allocation. Because each cluster functions as an independent FAISS index, the Gradient Boosting Regressor can modulate the $nprobe$ parameter for each (query, cluster) pair. This decoupling allows the system to invest computational effort only in shards where relevant documents are likely to reside, whereas a monolithic architecture is forced to apply a conservative, worst-case search depth across the entire dataset to maintain recall.

The tree’s internal nodes serve as natural semantic checkpoints and aggregation points, mirroring the intrinsic hierarchy of the embedding manifold. Each cluster's centroid acts as a geometric summary of the specific region it covers, allowing a single matrix multiplication at query time to immediately rank clusters by likely relevance. This alignment ensures that sharding is never arbitrary; rather, it provides a lightweight relevance signal that is only mathematically meaningful because the partitioning assigns a coherent geometric identity to each cluster. Furthermore, by delegating partial top-$k$ aggregation to internal nodes, Aldebaran eliminates the single-coordinator bottleneck, ensuring that merge costs scale sublinearly as $O(\log N)$ rather than linearly as $O(N)$ \cite{10.1016/S0022-0000}.

As illustrated in Figure~\ref{fig:high-level}, the execution flow begins when \darkcircle{1} the host CPU receives the encoded query from the GPU. To initiate \darkcircle{2} feature collection, the host \darkcircle{3} broadcasts the query to all CPUs in the cluster. Subsequently, \darkcircle{4} each CPU computes and returns its local feature set to the host. Utilizing these features, the host \darkcircle{5} predicts the optimal $nprobe$ values and \darkcircle{6} dispatches these personalized search depths back to the CPUs. Each CPU then executes a parallel search within its local index based on the assigned budget.

The retrieval phase concludes as \darkcircle{7} the CPUs transmit their local top-$k$ results back toward the host. Unlike a flat search where a single coordinator handles all merging, Aldebaran utilizes its tree topology to distribute the computational load; internal nodes perform intermediate $k$-selection to ensure only the top-$k$ documents are stored at any given time. Once the host receives the refined candidates from its immediate children, \darkcircle{8} it performs the final aggregation and \darkcircle{9} streams the consolidated top-$k$ documents back to the GPU to complete the inference cycle.

\label{sec:setup}

\begin{figure*}[t]
\vspace{-0pt}
  \includegraphics[width=2.1\columnwidth, scale=0.3]{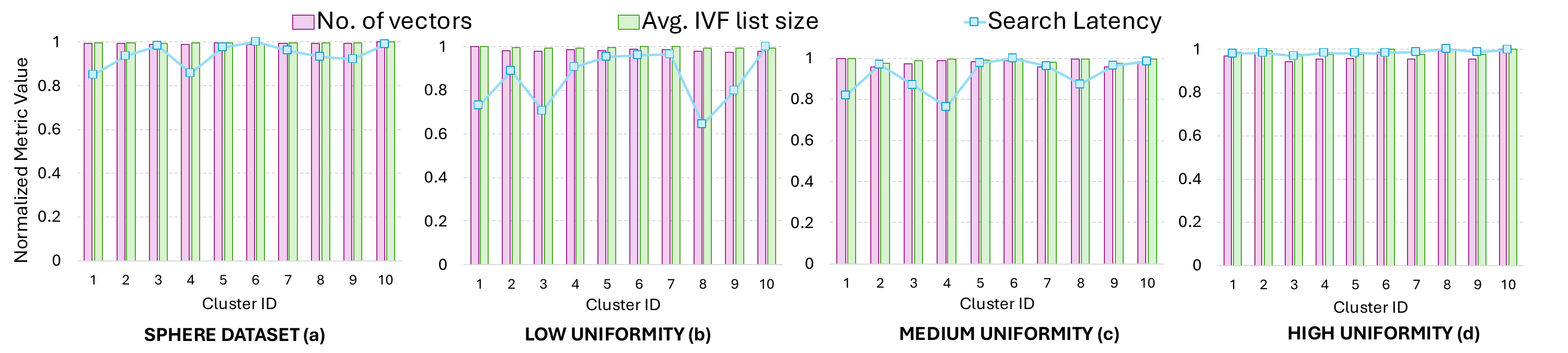}
  \vspace{-20pt}
  \caption{Load imbalance across CPU clusters for SPHERE (a) and synthetic datasets (b-d) with Aldebaran's micro-clustering. Metrics are normalized to the maximum observed value within each dataset. High skew in vector distribution leads to significant latency variance.}
  \label{fig:load-imbalance-aldebaran}
  \vspace{-10pt}
\end{figure*}

\section{Experimental Setup}

\textbf{Baselines:} We evaluate Aldebaran against three state-of-the-art distributed RAG frameworks: Hermes~\cite{hermes}, PipeRAG~\cite{piperag}, and RAGCache~\cite{ragcache}, as well as a standard unoptimized RAG pipeline. For multi-node simulation, we utilize the open-source simulation tool provided by Hermes~\cite{hermes}.

\textbf{Models and Datasets:} Query embeddings are generated at runtime using the BGE-Large encoder~\cite{bge_embedding}. For the generation stage, we utilize a diverse suite of Large Language Models (LLMs), including Llama-3.2-3B~\cite{touvron2023llamaopenefficientfoundation}, and Gemma-2 (9B)~\cite{gemmateam2024gemmaopenmodelsbased}. Similar to prior work \cite{hermes}, our baseline configuration assumes an input sequence length of 512 tokens and a generated output of 256 tokens. We employ a retrieval stride length of 16 tokens, which means we retrieve documents every 16 tokens. 

\textbf{Retrieval Indices:} Our primary evaluations are conducted on the SPHERE dataset~\cite{sphere}, providing a real-world, web-scale benchmark for vector retrieval. To explore extreme-scale scenarios, we supplement these with synthetic indices modeled after the distribution characteristics similar to Hermes~\cite{hermes}. Unless otherwise specified, all results refer to the SPHERE dataset. We set the number of CPU clusters to 10 for all distributed index experiments, maintaining parity with the experimental configuration established by Hermes \cite{hermes}. 

\textbf{Accuracy Metrics:} We evaluate retrieval performance using query sets from TriviaQA-test~\cite{joshi2017triviaqalargescaledistantly} and HotpotQA~\cite{yang2018hotpotqadatasetdiverseexplainable}. Ground-truth rankings are established via exhaustive brute-force search. We measure accuracy using normalized discounted cumulative gain (NDCG), which accounts for both the relevance and the precise ranking order of the top-$k$ results. We set the number of retrieved documents to $k=5$ by default, mirroring the setup used in Hermes.

\textbf{Hardware and Software Environment:} Retrieval experiments are executed on an Intel(R) Xeon(R) w5-2565X (16 cores) using the FAISS library~\cite{douze2024faiss} for accelerated ANN search. Inference tasks are performed on an NVIDIA RTX PRO 6000 Blackwell GPU using the vLLM engine~\cite{kwon2023efficient} under FP16 precision. Energy consumption is profiled via the Intel RAPL interface \cite{10.1145/3177754} for CPU-based retrieval and the NVML (nvidia-smi) library for GPU-based inference.

\textbf{Model Training}: The Gradient Boosting Regressor (GBR) is trained using a combined dataset of 10,000 queries, with half from TriviaQA \cite{joshi2017triviaqalargescaledistantly} and the other half from HotpotQA \cite{yang2018hotpotqadatasetdiverseexplainable}. To ensure robust performance across varying search conditions, the model is trained on diverse retrieval configurations. The combined query set is partitioned into an 80/20 split for training and validation, respectively, to prevent overfitting and ensure the generalizability of the search budget predictions.

\label{sec:eval}

\section{Evaluation}

Our evaluation addresses four objectives. First, we demonstrate that micro-clustering alleviates load imbalance across CPU clusters and that adaptive querying reduces search latency, yielding end-to-end gains in both speed and energy efficiency. Second, we establish that these gains do not compromise retrieval accuracy. Third, we compare the overhead of our budget prediction model against sampling-based baselines. Finally, we conduct an ablation study to characterize the trade-offs in our design.

\subsection{Load Distribution Analysis}
\label{subsec:load}

\begin{figure}[b]
    \centering
    \vspace{-16pt}
    \includegraphics[width=0.32\textwidth, scale=0.4]{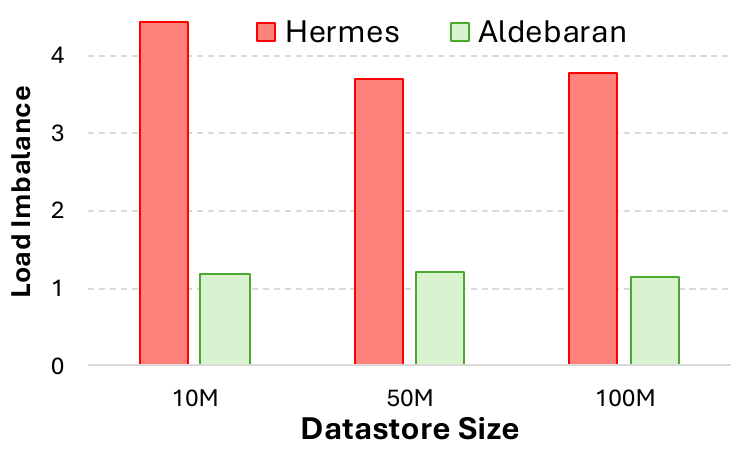}
    \vspace{-10pt}
    \caption{Load imbalance across Hermes and Aldebaran for various SPHERE datastore sizes \cite{sphere}. Imbalance is quantified as the average latency differential between the slowest and fastest clusters during the searching phase. }
    \label{fig:load_imbalance_diff}
\end{figure}

\begin{figure*}[t]
\vspace{-0pt}
  \includegraphics[width=2.1\columnwidth, scale=0.3]{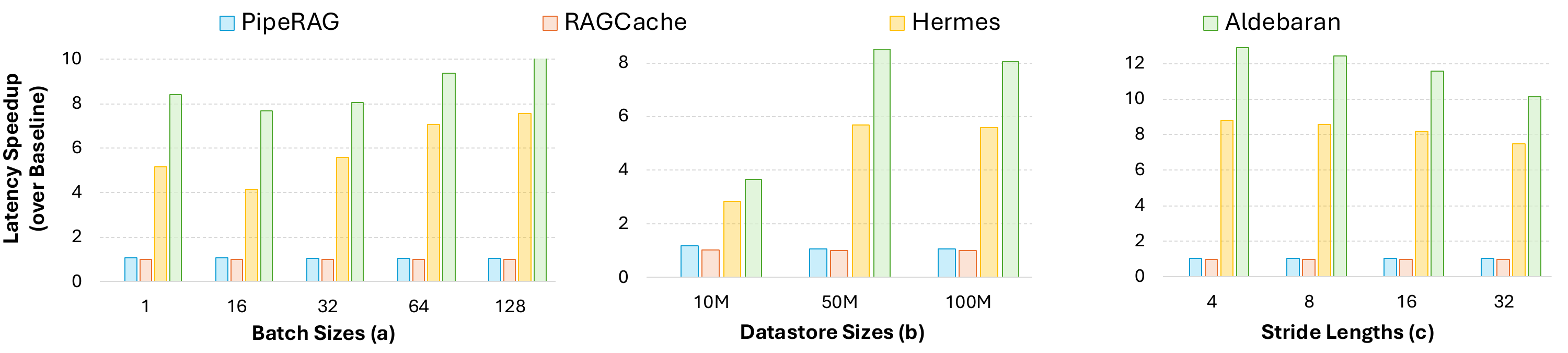}
  \vspace{-20pt}
  \caption{Comparative performance of Aldebaran against state-of-the-art RAG acceleration techniques. Speedup is measured relative to an unoptimized RAG baseline across varying batch sizes, datastore scales, and retrieval frequencies (stride lengths).}
  \label{fig:e2e_latency}
  \vspace{-10pt}
\end{figure*}

We begin by addressing our main motivation: the critical challenge of load imbalance in traditional $k$-means-based datastore partitioning. As load imbalance is primarily a function of both data uniformity and dataset scale, we evaluate our approach through both lenses by first varying the distribution uniformity (Figure~\ref{fig:load-imbalance-aldebaran}) and subsequently scaling the datastore size (Figure~\ref{fig:load_imbalance_diff}). While Figure~\ref{fig:load-imbalance-hermes} exposes the severe latency bottlenecks inherent in existing techniques, Figure~\ref{fig:load-imbalance-aldebaran} demonstrates the impact of Aldebaran’s micro-clustering in achieving a more equitable distribution of vectors across IVF list.
Even in the worst-case scenario, the low-uniformity distribution (Figure~\ref{fig:load-imbalance-aldebaran}b), Aldebaran achieves a significant speedup, reducing the latency differential to 1.43$\times$ compared to the 5.26$\times$ imbalance observed in Hermes. While the extreme non-uniformity of this data can cause localized latency variations due to inherent outliers, the overall performance remains more stable than the baseline.
For the medium (c) and high-uniformity (d) cases, the plots demonstrate that Aldebaran consistently maintains a lower imbalance than Hermes. This trend is further evidenced by the SPHERE dataset (a), where the imbalance is reduced from 4.37$\times$ to 1.17$\times$. These improvements are corroborated across varying datastore sizes in Figure~\ref{fig:load_imbalance_diff}, confirming that micro-clustering effectively mitigates the load imbalance bottleneck. These gains provide the foundation for the end-to-end performance improvements in the RAG system discussed in the following section.

\subsection{End-to-End Performance Analysis}

To understand how load imbalance alleviation and adaptive searching translate to real-world performance, we evaluate Aldebaran’s impact on the full LLM processing pipeline. As vector datastore sizes increase, the retrieval phase becomes the dominant bottleneck, a phenomenon established by prior work \cite{hermes}. Consequently, the end-to-end latency of the system is highly sensitive to the efficiency of the search phase; any optimization that accelerates retrieval should yield a proportional speedup in total processing time. Figure~\ref{fig:e2e_latency} visualizes this impact across varying variable settings, including query batch sizes, datastore scales, and retrieval frequencies, comparing Aldebaran against a baseline RAG implementation and several state-of-the-art acceleration techniques.

\textbf{Impact of Batch Size:} In Figure~\ref{fig:e2e_latency}(a), we observe the performance across different batch sizes for the 100M dataset. On average, Aldebaran achieves a speedup of 1.52$\times$ over Hermes, 8.39$\times$ over PipeRAG, and 8.72$\times$ over RAGCache. The substantial gap between Aldebaran and the latter two systems stems from their use of monolithic indices. PipeRAG and RAGCache must search across CPU clusters without semantic partitioning, making distributed searching tedious and inefficient.

While Hermes utilizes a two-tier semantic searching system, it suffers from two significant overheads that Aldebaran addresses. \textbf{(1)} Hermes relies on vanilla k-means clustering, which leads to the load imbalances discussed in Section 3.1. Furthermore, \textbf{(2)} Hermes requires a dedicated sampling phase to determine which clusters to search deeply; this \textit{search before the search} adds a latency tax that grows alongside the datastore. In contrast, Aldebaran’s micro-clustering allows us to parallelize work across all 10 available CPU clusters effectively. Rather than searching only a few clusters deeply, we distribute the workload evenly so that every cluster contributes to the result, finishing the parallel task significantly faster.

\textbf{Scalability with Datastore Size:} Figure~\ref{fig:e2e_latency}(b) illustrates the speedup across different datastore sizes (10M to 100M) taken from the SPHERE \cite{sphere} datasets. We observe higher latency speedups for the 50M and 100M datasets compared to the 10M baseline. This is because search effort increases naturally with dataset cardinality; as the IVF list sizes grow, the retrieval phase becomes a more severe bottleneck in the end-to-end pipeline.

By applying Aldebaran’s acceleration, the relative benefit increases as the search phase occupies a larger portion of the execution time. Across all batch sizes, Aldebaran achieves speedups of 1.26$\times$ and 1.61$\times$ over Hermes for the 10M and 100M datasets, respectively. Compared to PipeRAG, these speedups reach 3.36$\times$ and 8.48$\times$, and against RAGCache, 3.84$\times$ and 8.86$\times$. 

\begin{figure}[h]
    \centering
    \vspace{-8pt}
    \includegraphics[width=0.40\textwidth, scale=0.4]{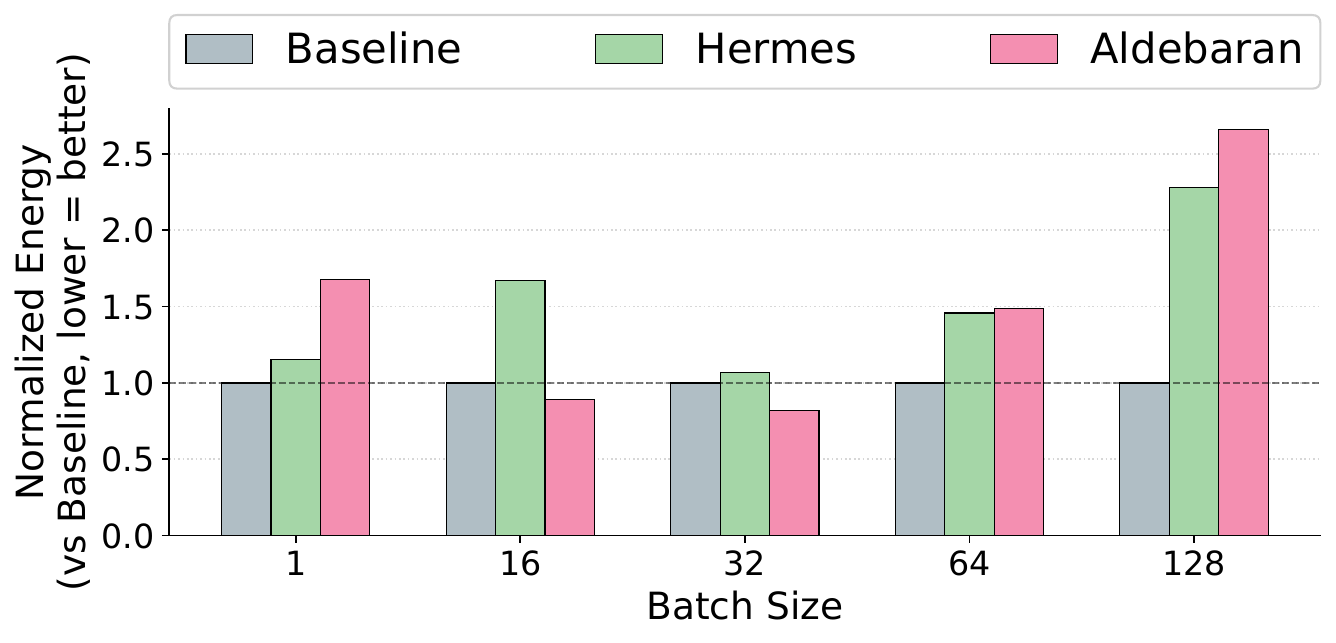}
    \vspace{-12pt}
    \caption{Energy consumption comparison between Aldebaran and Hermes across varying batch sizes on the 100M datastore. }
    \label{fig:energy}
    \vspace{-12pt}
\end{figure}

\textbf{Retrieval Frequency:}. We further vary the retrieval frequency in Figure~\ref{fig:e2e_latency}(c) for the 100M dataset. A lower stride length implies more frequent retrieval, which intensifies the pressure on the retrieval pipeline. Across varying stride lengths, Aldebaran achieves an average speedup of 1.42$\times$ over Hermes, 11.56$\times$ over PipeRAG, and 11.68$\times$ over RAGCache. All experiments in this section were conducted using the Llama-3.2-3B model, and we provide additional ablation studies on various other model architectures in the following sections to demonstrate the generalizability of our framework.

\begin{figure}[b]
    \centering
    \vspace{-12pt}
    \includegraphics[width=0.40\textwidth, scale=0.4]{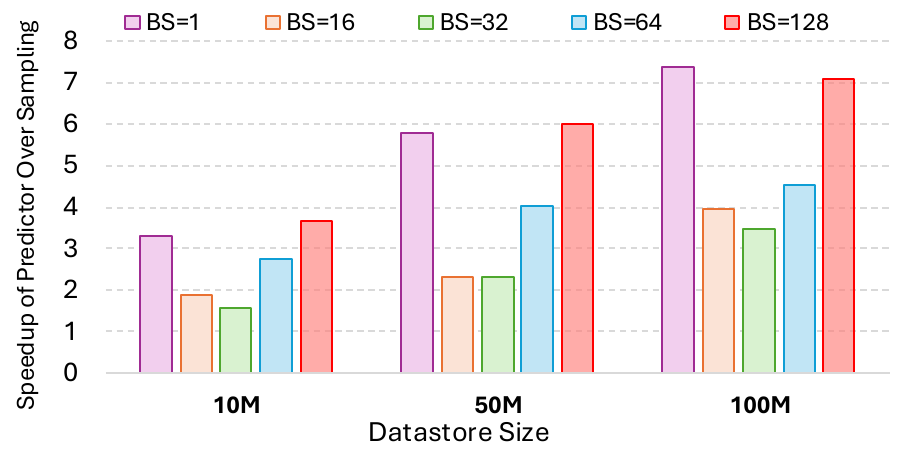}
    \vspace{-12pt}
    \caption{Speedup of model inference over the sampling phase of prior work \cite{hermes} across varying batch sizes (BS) for different datastores.}
    \label{fig:predictor}
\end{figure}

\begin{figure*}[t]
\vspace{-0pt}
  \includegraphics[width=2.1\columnwidth, scale=0.3]{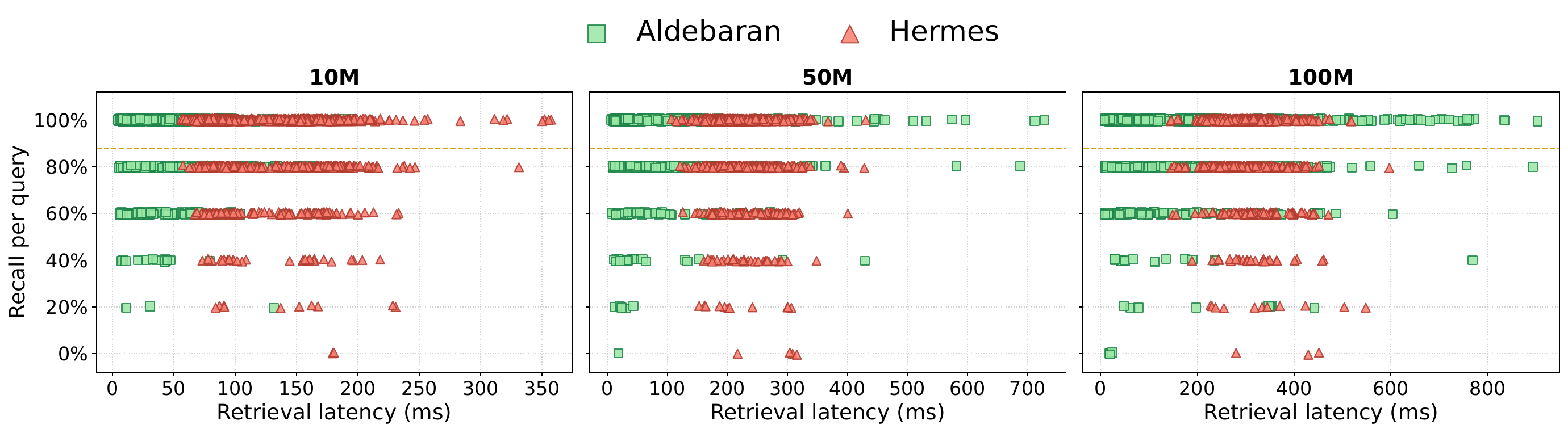}
  \vspace{-20pt}
  \caption{Recall vs. latency for Aldebaran’s GBR-based adaptive search and Hermes’ static selection on the HotpotQA \cite{yang2018hotpotqadatasetdiverseexplainable} validation set across different datastore setups.}
  \label{fig:model_eval}
  \vspace{-4pt}
\end{figure*}

\textbf{End-to-End Energy Consumption:} We performed an energy consumption analysis on our largest datastore (100M entries). Since energy is a function of both power and time, we evaluated the trade-offs between our two systems. While Aldebaran completes its computations faster than Hermes, it must search all 10 clusters simultaneously. In contrast, Hermes spends more time searching a subset of clusters deeply, allowing the remaining clusters to operate in a lower power state, thereby reducing overall energy consumption. As shown in Figure \ref{fig:energy}, the relative efficiency depends on the workload as Aldebaran is more energy-efficient at batch sizes of 16 and 32, whereas Hermes outperforms it at larger batch sizes. Both systems were compared against a baseline single-cluster index, which represents the theoretical maximum efficiency as it avoids the overhead of distribution. 

This crossover stems from a fundamental difference in cluster utilization. Aldebaran actively engages all 10 CPU clusters in parallel, completing retrieval faster and yielding net energy savings at moderate batch sizes despite higher instantaneous power draw. Hermes, by contrast, searches only 3 of 10 clusters while placing the remaining 7 under DVFS, reducing peak power but extending the retrieval window and sacrificing parallelism. At large batch sizes, this selective activation gives Hermes a lower power-time product as the latency gap narrows. However, this energy difference is a direct consequence of Aldebaran's full-cluster parallelism, which is precisely what enables its superior recall and lower end-to-end latency, making the tradeoff favorable for any deployment where response time and retrieval quality are the primary constraints.

\subsection{Adaptive Query Budget Prediction}

To justify replacing the traditional sampling-based approach with a learned predictor, we must evaluate the relative overhead introduced to the retrieval pipeline. We define our predictor’s total latency as the sum of feature collection and model inference, comparing it directly against the sampling stage overhead in Hermes \cite{hermes}. Our objective is to demonstrate that replacing a heuristic-based search with a predictive model does not merely trade one computational bottleneck for another.

As illustrated in Figure~\ref{fig:predictor}, the predictor overhead is consistently lower than that of the sampling phase, particularly at scale. In a sampling-based approach, a fixed nprobe (e.g., 8) is required to identify candidate clusters; as the datastore scales, the resulting traversal of increasingly deep IVF lists incurs a linear growth in latency. In contrast, our feature computation is decoupled from list depth, operating instead on a fixed set of centroids. This architectural shift yields up to an 8$\times$ speedup, with the performance advantage widening as dataset size increases.

Interestingly, we observe a non-linear relationship between speedup and batch size. At Batch Size (BS) = 1, the speedup is quite pronounced because the overhead of a small-scale FAISS search (used for sampling) is dominated by instruction-level latency and poor data locality. At moderate batch sizes (e.g., BS = 32), the underlying FAISS implementation achieves higher SIMD efficiency and better amortizes fixed costs, slightly narrowing the speedup gap. However, as we scale to BS = 128, the increased memory traffic and computational demand of searching large IVF lists begin to saturate the available memory bandwidth, causing the sampling overhead to resurge. Consequently, our predictive approach, which maintains a significantly lower and more stable computational footprint, demonstrates superior scalability across both dataset volume and batch dimensionality.

\subsection{Retrieval Accuracy and Latency Trade-offs}

\begin{figure}[h]
    \centering
    \vspace{-12pt}
    \includegraphics[width=0.40\textwidth, scale=0.4]{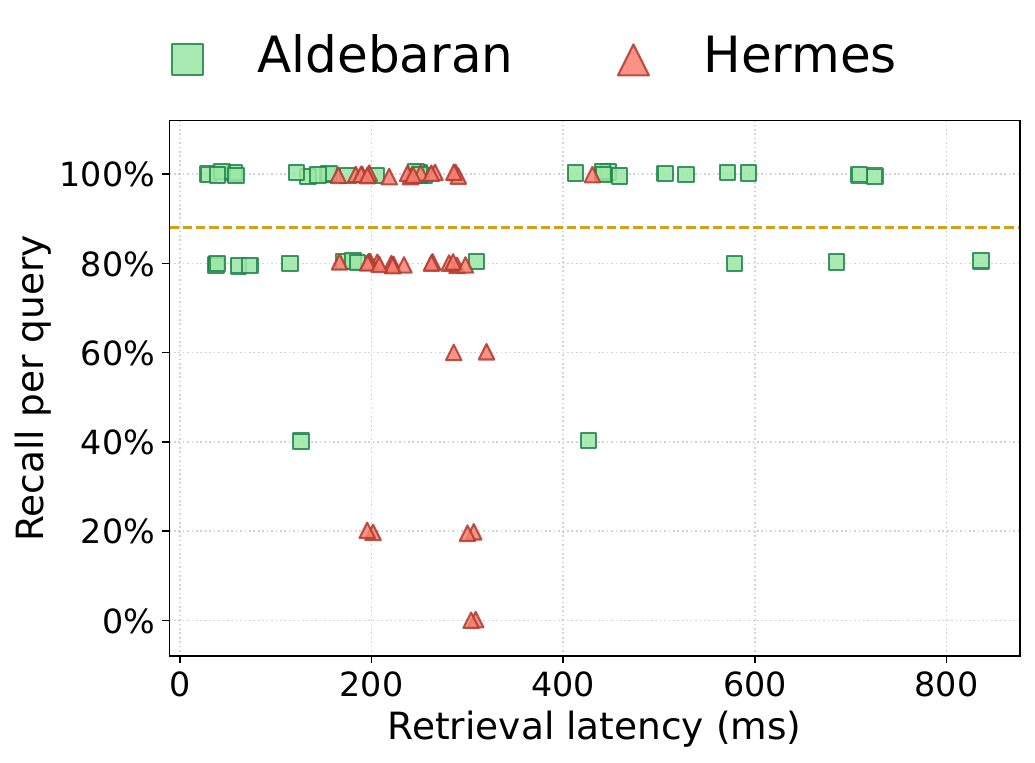}
    \vspace{-14pt}
    \caption{A focused view of the 100M datastore queries from Figure~\ref{fig:model_eval} exhibiting high intrinsic difficulty. Aldebaran prioritizes accuracy by scaling search depth.}
    \label{fig:100m-zoom}
    \vspace{-10pt}
\end{figure}

To evaluate Aldebaran in a real-world setting, we performed retrieval across 1,000 queries from the HotpotQA dataset \cite{yang2018hotpotqadatasetdiverseexplainable} across various datastore configurations. Figure~\ref{fig:model_eval} illustrates the relationship between retrieval recall, defined as the fraction of top-k documents matching the brute-force ground truth, and the corresponding retrieval latency. The primary objective of our model is to simultaneously maximize recall while minimizing latency, ensuring that the LLM receives the most relevant context without incurring a performance penalty.

Across all configurations, the majority of Aldebaran’s data points are concentrated in the lower-latency area compared to Hermes. While some data points in the 50M and 100M datastores appear on the higher-latency side, this is a deliberate result of our adaptive search ensuring high recall for intrinsically difficult queries. Our framework is designed to satisfy a baseline recall threshold before optimizing for speed, as sacrificing accuracy for latency would undermine the factual reliability of the RAG system.

To further analyze the high-latency instances, Figure~\ref{fig:100m-zoom} zooms in on queries characterized by high difficulty that require greater search depth. In such specific cases, Aldebaran successfully adapts its search budget to achieve 91\% recall, whereas Hermes remains limited to 77.5\%. While our system may not offer a significant speedup over Hermes in these high-difficulty instances, it ensures that retrieval accuracy is strictly maintained where static methods fail.

On average, the performance gains across datastore scales remain robust. At the 10M scale, Aldebaran achieves 91.19\% recall versus 90.33\% for Hermes, while delivering a 3.29$\times$ retrieval latency speedup. This trend continues at 50M, where Aldebaran maintains 91.2\% recall compared to 88\% for Hermes with a 2.74$\times$ speedup, and at 100M, where Aldebaran reaches 90\% recall against 89\% for Hermes while providing a 1.84$\times$ improvement in retrieval latency.

\begin{figure}[b]
    \centering
    \vspace{-12pt}
    \includegraphics[width=0.48\textwidth, scale=0.7]{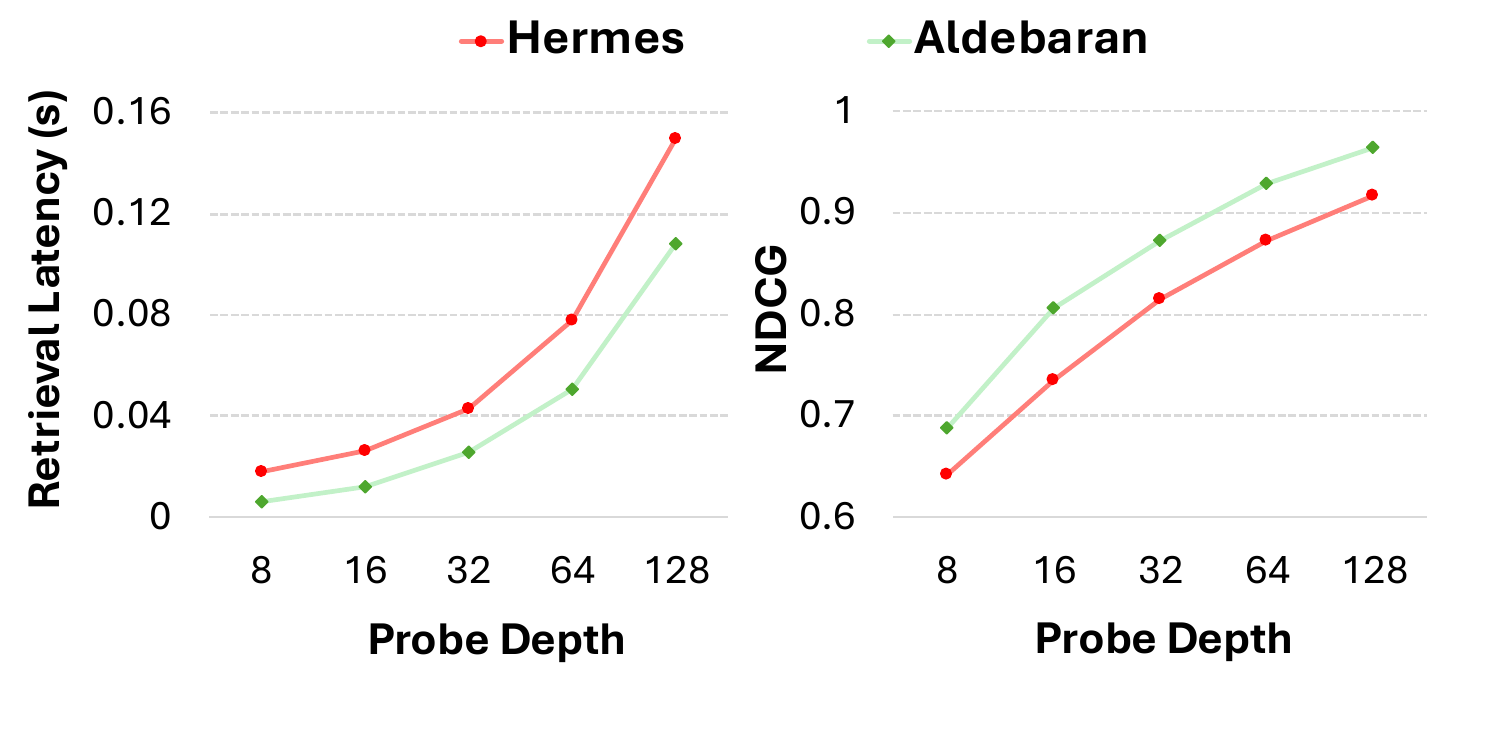}
    \vspace{-12pt}
    \caption{Latency-Accuracy Trade-off. A comparison of retrieval latency versus NDCG for Hermes and Aldebaran across varying nprobe configurations.}
    \label{fig:nprobe_analysis}
    \vspace{-15pt}
\end{figure}

To understand why Aldebaran achieves these performance gains, we conduct an atomic analysis of the trade-offs between search depth and accuracy. Figure~\ref{fig:nprobe_analysis} illustrates the relationship between the $nprobe$ parameter and Normalized Discounted Cumulative Gain (NDCG) using TriviaQA queries. Two primary factors drive Aldebaran's superiority over the static approach used in Hermes. First, at any given $nprobe$, Aldebaran achieves significantly lower retrieval latency because it eliminates the sampling overhead and leverages load-balanced clusters to prevent stragglers from throttling parallel execution. In contrast, Hermes relies on a static search depth that often results in \textit{overpaying} computational costs for easy queries or \textit{underpaying} for complex ones, which directly degrades NDCG.

Second, Aldebaran achieves higher NDCG at lower search depths; at $nprobe=32$, Aldebaran nears 90\% recall, whereas Hermes remains closer to 80\%. This accuracy stems from our micro-clustering strategy, which decouples semantic grouping from physical sharding. By scattering semantic groups across all available CPU clusters, Aldebaran ensures that every node performs a shallow, high-speed search in parallel. This maximized parallelism allows the system to capture relevant documents across the entire embedding space much faster than a deep search restricted to a few unbalanced shards.

\subsection{Ablation Studies}

\begin{figure}[t]
    \centering
    \vspace{-10pt}
    \includegraphics[width=0.38\textwidth, scale=0.4]{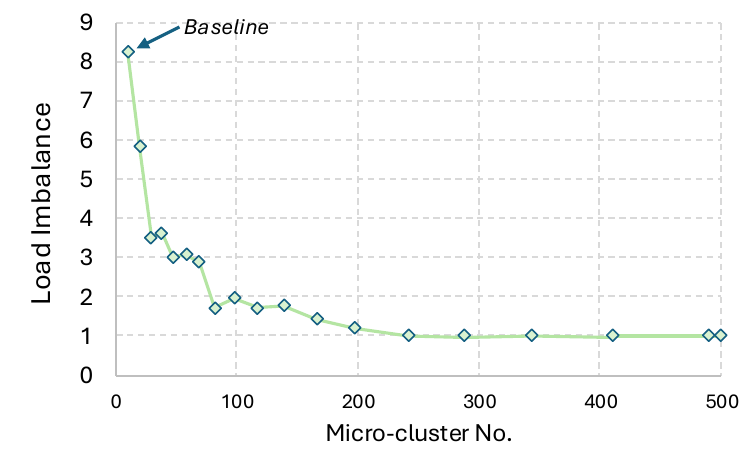}
    \vspace{-12pt}
    \caption{Impact of Micro-cluster Count on Load Imbalance}
    \label{fig:micro_cluster_ablation}
    \vspace{-20pt}
\end{figure}

\textbf{Impact of Micro-cluster Count on Load Imbalance}. We conducted an ablation study to evaluate how the number of micro-clusters affects load distribution. This analysis was performed using a synthetic low-uniformity dataset to represent our worst-case scenario. As shown in Figure~\ref{fig:micro_cluster_ablation}, when the number of micro-clusters is set to 10, the system defaults to vanilla $k$-means, serving as our baseline. As we increase the count, we observe that the load balance plateaus starting at approximately 200 micro-clusters. Beyond this point, the distribution of vectors becomes highly equitable, resulting in nearly equivalent average list sizes across the clusters.

\begin{figure*}[t]
\vspace{-0pt}
  \includegraphics[width=2.1\columnwidth, scale=0.25]{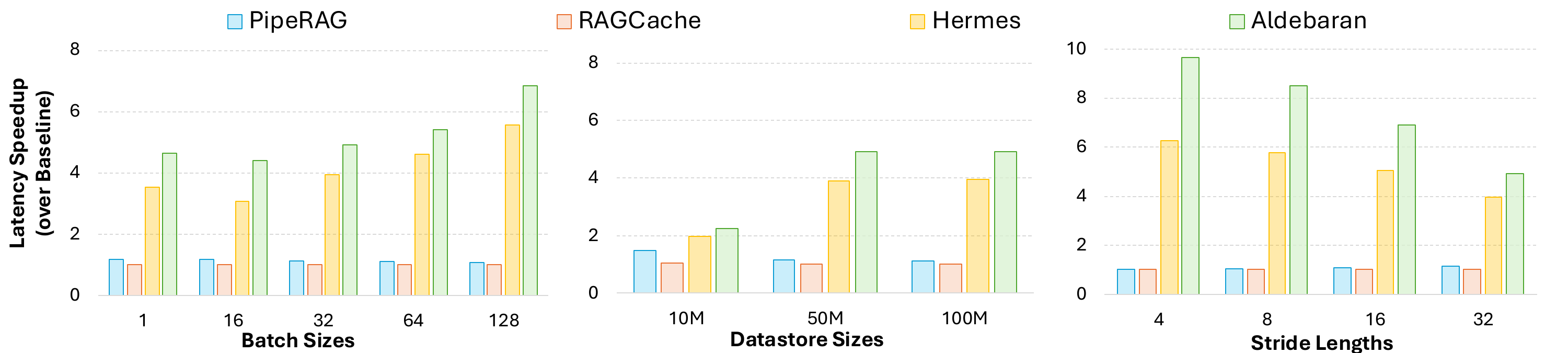}
  \vspace{-20pt}
  \caption{Comparative performance of Aldebaran against state-of-the-art RAG acceleration techniques on Gemma-2 (9B). Speedup is measured relative to an unoptimized RAG baseline across varying batch sizes, datastore scales, and retrieval frequencies (stride lengths).}
  \label{fig:gemma}
  \vspace{-10pt}
\end{figure*}

\textbf{Generalizability Across LLM Architectures:} To ensure that our performance gains are not model-specific, we evaluate the end-to-end speedup of Aldebaran using the Gemma-2 (9B) model \cite{gemmateam2024gemmaopenmodelsbased}. As illustrated in Figure~\ref{fig:gemma}, the system exhibits performance trends consistent with those observed in Figure~\ref{fig:e2e_latency}. Despite the increased computational load of the 9B parameter generation stage, Aldebaran yields superior performance gains over the baselines, demonstrating robust scalability across varying batch sizes, datastore scales, and stride lengths.

\begin{figure}[h]
    \centering
    \includegraphics[width=0.35\textwidth, scale=0.2]{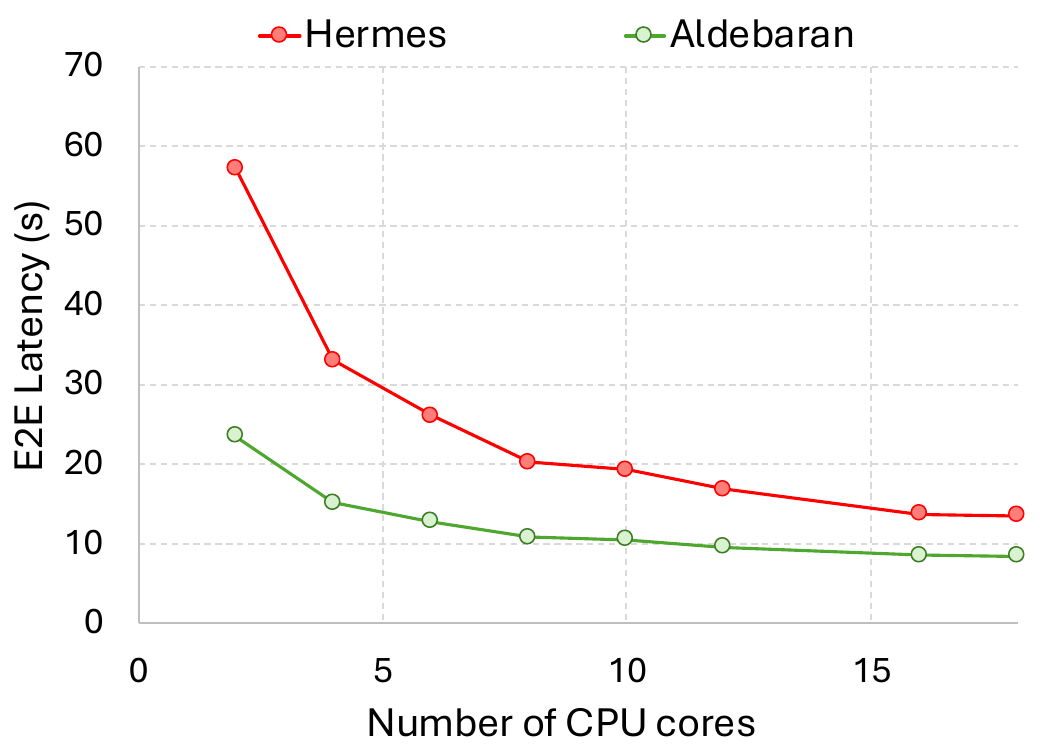}
    \vspace{-12pt}
    \caption{Performance comparison of Aldebaran and Hermes against the RAG baseline across varying CPU core counts. }
    \label{fig:cores_scaling}
    \vspace{-16pt}
\end{figure}

\textbf{CPU Cores Scaling:} Figure \ref{fig:cores_scaling} varies the CPU core count to isolate its effect on end-to-end latency (100M datastore, Gemma-2 9B, batch size 32). Aldebaran’s performance advantage is most pronounced at low core counts where retrieval dominates, before stabilizing at a $1.6\times$ margin as both systems saturate at roughly 16 cores due to fixed generation costs and irreducible retrieval floors. Notably, Hermes plateaus higher because its data layout creates an imbalanced bottleneck shard with an irreducible scan cost $3\times$ that of Aldebaran’s balanced shards. While provisioning more cores cannot overcome this structural layout constraint, rebalancing shards via micro-clustering allows Aldebaran to match Hermes’ best performance using just a third of the cores

\begin{figure}[b]
    \centering
    \vspace{-10pt}
    \includegraphics[width=0.35\textwidth, scale=0.10]{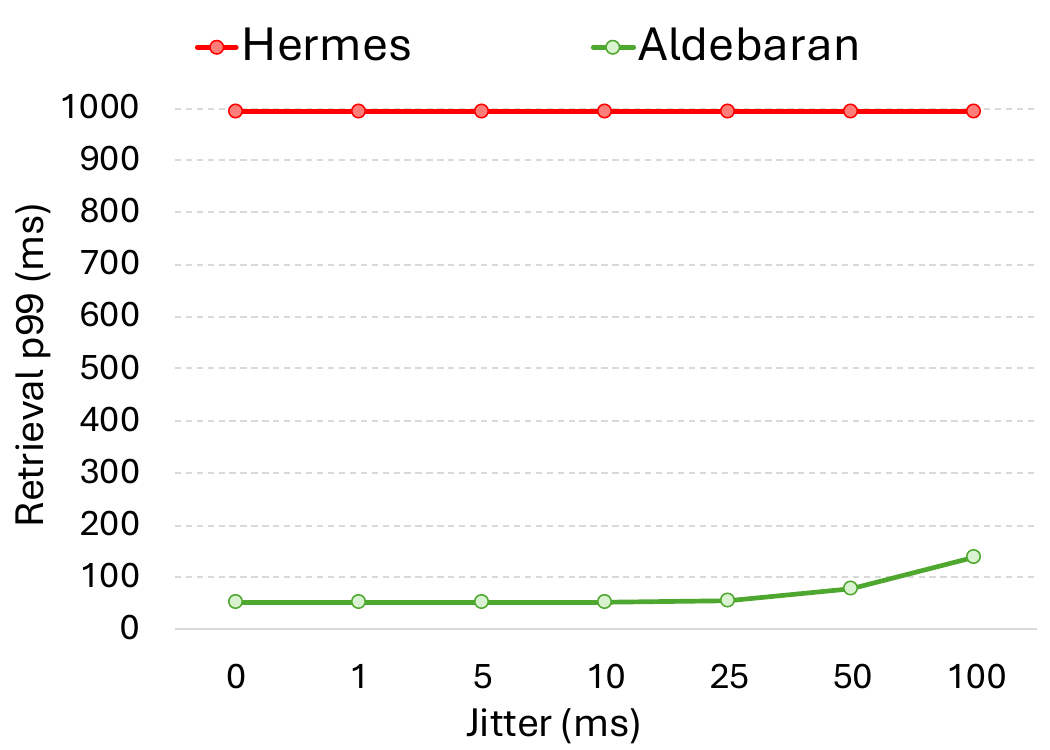}
    \vspace{-12pt}
    \caption{Network sensitivity of Aldebaran and Hermes to transient congestion injected on a cluster. }
    \label{fig:network-sensitivity}
    \vspace{-18pt}
\end{figure}

\textbf{Network Sensitivity Analysis}: To evaluate how network congestion impacts Aldebaran, we inject up to 100ms of jitter into the retrieval phase of a single node, well exceeding typical intra-datacenter tail RTTs. We report retrieval $p99$ rather than end-to-end $p99$ because the congestion targets the distributed retrieval phase, making this the most exposed view of its impact. As shown in Figure~\ref{fig:network-sensitivity}, single-node congestion does not disproportionately degrade Aldebaran as its retrieval latency remains flat across the realistic regime ($\le$10ms of RTTs) and rises only gradually under pathological congestion, maintaining a $20\times$ advantage over Hermes within the realistic range and $\sim$$7\times$ at 100ms. Conversely, Hermes’ apparent insensitivity reflects masking rather than structural resilience; its severe data-skew straggler already dominates retrieval, hiding the network slowdown beneath an architectural bottleneck that Aldebaran eliminates.

\label{conclusion}

\section{Related Works}
Lewis et al. introduced RAG as a general-purpose framework combining parametric and non-parametric memory for language generation~\cite{lewis2021retrievalaugmentedgenerationknowledgeintensivenlp}, establishing the dense vector index as the backbone of modern knowledge-intensive NLP systems. Subsequent work has accelerated the RAG pipeline through pipelining~\cite{piperag}, caching~\cite{ragcache}, systematic serving optimization~\cite{10.1145/3695053.3731093}, and co-optimization of generation and retrieval~\cite{hu2025hedraragcoordinatingllmgeneration}. On the retrieval side, ANN search methods form the foundation of large-scale vector datastores: FAISS~\cite{johnson2017billionscalesimilaritysearchgpus} provides efficient IVF-based search with optional product quantization, HNSW~\cite{malkov2018efficientrobustapproximatenearest} achieves strong recall-throughput trade-offs through hierarchical graph traversal, and DiskANN~\cite{diskann-github} extends billion-scale search to SSD-resident indices. Distributing these indices across nodes introduces fundamental bottlenecks: sharding graph-based indexes causes cross-node access to constitute over 80\% of search steps~\cite{xu2025scalabledistributedvectorsearch}, while standard k-means partitioning produces unbalanced cluster sizes that create straggler bottlenecks at scale~\cite{jiang2025ragstackcooptimizingragquality}. Aldebaran closes this gap through micro-clustering, decoupling semantic grouping from physical sharding to enforce balanced load distribution without sacrificing retrieval accuracy.

\section{Conclusions}

Large-scale RAG systems face two fundamental and compounding bottlenecks: load imbalance across distributed CPU datastores, and static search budgets that treat all queries as equally expensive. Aldebaran addresses both through a tightly integrated algorithm-system co-design. Our micro-clustering algorithm decouples semantic grouping from physical sharding, providing a load-balanced partitioning that eliminates the straggler effect without sacrificing retrieval coherence. Our adaptive query search leverages a lightweight Gradient Boosting Regressor to predict per-query search depth from cheap centroid-level features, ensuring that computational effort is proportional to query difficulty rather than uniformly over-provisioned. Together, these contributions transform distributed RAG retrieval from a rigid, imbalance-prone pipeline into a workload-aware architecture that scales gracefully with datastore size and query diversity.

Our evaluation demonstrates that these gains are robust and practical. Aldebaran consistently outperforms state-of-the-art distributed RAG systems across varying batch sizes, datastore scales, and retrieval frequencies, achieving up to 1.61$\times$ speedup over the strongest distributed baseline and over 8$\times$ over monolithic systems. Critically, these latency improvements do not come at the cost of accuracy as Aldebaran reaches 91\% recall on difficult queries where static baselines plateau at 77.5\%, and our adaptive predictor introduces less overhead than the sampling phase it replaces. As RAG systems continue to scale toward billion-vector datastores, the principles underlying Aldebaran, balanced partitioning, workload-aware search, and co-designed cluster topology provide a principled foundation for efficient, accurate retrieval at scale.

\newpage


\bibliographystyle{ACM-Reference-Format}
\bibliography{sample-base}

\end{document}